\pdfoutput=1
\documentclass[letterpaper]{article} %
\usepackage{aaai2027}  %
\usepackage[hyphens]{url}  %
\usepackage{graphicx} %
\usepackage{natbib}  %
\usepackage{caption} %
\usepackage{algorithm}
\usepackage{algorithmic}

\usepackage{newfloat}
\usepackage{listings}
\DeclareCaptionStyle{ruled}{labelfont=normalfont,labelsep=colon,strut=off} %
\floatstyle{ruled}
\newfloat{listing}{tb}{lst}{}
\floatname{listing}{Listing}

\usepackage{booktabs}
\usepackage{amsfonts}
\usepackage{amsmath}
\usepackage{nicefrac}
\usepackage{microtype}
\usepackage{multirow, makecell, pifont}
\usepackage{subcaption}
\usepackage{xcolor}
\usepackage{soul}

\newcommand{\cmark}{\ding{51}}
\newcommand{\xmark}{\ding{55}}

\usepackage{array}
\soulregister{\textit}{1}
\soulregister{\ref}{1}
\newif\ifcrfinal
\crfinaltrue
\ifcrfinal
  
  \newcommand{\jmst}[1]{}
  \newcommand{\jmcolor}{}
  
\else

  \newcommand{\jmst}[1]{\textcolor{blue}{\st{#1}}}
  \newcommand{\jmcolor}{\color{blue}} %
\fi
\newcolumntype{B}{>{\jmcolor}c}

\title{FakeFlickr: A Paired Benchmark for AI-Generated Image Detection with Recursive Generative Inpainting}
\author{
    Marek Lechowicz\textsuperscript{\rm 1,\rm 4},
    Jacek Ma\'{n}dziuk\textsuperscript{\rm 2,\rm 1,\rm 3}
}
\affiliations{
    \textsuperscript{\rm 1}Faculty of Computer Science, AGH University of Krakow, Kraków, Poland\\
    \textsuperscript{\rm 2}Faculty of Mathematics and Information Science, Warsaw University of Technology, Warsaw, Poland\\
    \textsuperscript{\rm 3}Center of Excellence in Artificial Intelligence, AGH University of Krakow, Kraków, Poland\\
    \textsuperscript{\rm 4}IDEAS Research Institute, Warsaw, Poland\\
    \texttt{lechowicz@agh.edu.pl}, \texttt{jacek.mandziuk@pw.edu.pl}
}

\nocopyright
\begin{document}

\maketitle

\begin{abstract}
As generative AI models produce increasingly realistic imagery, detecting synthetic content has become a critical research objective. However, existing benchmarks often introduce semantic biases or miss modern, high-resolution multi-stage manipulation pipelines. We introduce FakeFlickr, a benchmark of 349,613 fully generated or locally edited images paired with 31,783 real photographs from Flickr30k. 
Every synthetic image shares the captions of its real counterpart, enabling controlled analyses that limit semantic shortcut learning. 
FakeFlickr also enables systematic investigation of \textit{recursive generative inpainting} -- local inpainting of images that are already AI-generated -- with two editors (FLUX.1-Fill and SDXL-Inpainting), each edit evaluated against its exact unedited base. Modern vision-language detectors 
achieve high accuracy in full-image fake detection, but their performance drops on recursive generative inpainting, where the real-versus-synthetic background cue is absent. Manipulation localization models struggle as well: fine-tuning recovers detection for a known editor, but transfer between editors holds only on real backgrounds. Current detectors appear to rely heavily 
on global cues and only weakly on local manipulation evidence, making FakeFlickr a useful testbed for more robust forensic tools.
\end{abstract}
\begin{links}
     \small\urlstyle{same}
     \link{Code}{github.com/marek-lechowicz/fakeflickr-benchmark}
     \link{Dataset}{huggingface.co/datasets/marek-lechowicz/FakeFlickr}
\end{links}

\section*{Introduction}

The rapid advance of generative AI models has led to a proliferation of highly realistic synthetic images. While these models unlock unprecedented creative capabilities, they also challenge visual authenticity and trust, making robust detection of AI-generated imagery a critical research objective.

Existing benchmarks, however, have certain limitations that hinder the development of robust and generalizable detectors. Large-scale datasets often contain a large proportion of images from older or lower-quality generators. For example, GenImage~\cite{zhu2023genimage} features approximately 2.6 million images and enables cross-generator evaluation; however, it predates the recent leap in generation quality. CNNSpot~\cite{wang2020cnnspot} relies almost entirely on older GAN-based architectures. Resolution and scale impose separate constraints: CIFake~\cite{bird2023cifake} is limited to 32$\times$32 pixel images, while Synthbuster~\cite{bammey2023synthbuster}, despite high-quality data from nine curated diffusion models, contains only 9,000 synthetic images. Other datasets introduce evaluation biases of their own: ImagiNet~\cite{boychev2024imaginet} assigns different generators to different semantic domains, conflating generation difficulty with detection difficulty. Chameleon~\cite{yan2024aide} collects existing images rather than generating them systematically, leaving generator identity unannotated and risking content imbalance between classes. AI-GenBench~\cite{pellegrini2025aigenbench} aggregates samples from prior benchmarks, inheriting their limitations rather than addressing them. Concurrent work extends text-guided inpainting forensics on real photographs~\cite{mareen2026tgif2}; still, existing benchmarks treat full-image synthesis and local inpainting as separate problems on disjoint data. Inpainting benchmarks such as Semi-Truths~\cite{pal2024semitruths}, BBC-PAIR~\cite{costanzino2025radar}, SAGI~\cite{giakoumoglou2025sagi}, OpenSDI~\cite{wang2025opensdi}, and Inpainting Exchange~\cite{nebioglu2026overrely} edit only real photographs; Recursive InPainting~\cite{conde2025rip} repeatedly re-inpaints real images to study information loss, without detection, and Stay-Positive~\cite{rajan2025staypositive} also builds its fakes from real images. Other recent benchmarks partially address these gaps. MS COCOAI~\cite{roy2025mscocoai} adopts a caption-grounded paired design and generates synthetic images from the same MS COCO captions used to describe real photos to reduce semantic bias. However, it covers only full-image generation and provides no annotations for local manipulations. WildFake~\cite{hong2024wildfake} contributes a hierarchically organized large-scale collection; however, like its predecessors, it does not address inpainting or multi-stage manipulation scenarios.

To our knowledge, no existing benchmark systematically studies the case where an AI model applies local inpainting to an image that is itself already synthetic --- a scenario we term \textit{recursive generative inpainting}. Since none of them edits a fully generated image, none can compare an edit with its own synthetic base.

\begin{table*}[t]
\centering
\setlength{\tabcolsep}{3pt}

{\small
\begin{tabular}{l c c c c c r r}
\toprule

\multirow{2}{*}{Dataset} & \multicolumn{2}{c}{Generator category} & \multirow{2}{*}{\makecell{Paired\\design}} & \multirow{2}{*}{\makecell{Inpainting /\\local manip.}} & \multirow{2}{*}{\makecell{Recursive\\gen. inpaint.}} & \multirow{2}{*}{\makecell{Real\\images}} & \multirow{2}{*}{\makecell{Fake\\images}} \\
\cmidrule(lr){2-3}
& GAN & Diffusion & & & & & \\
\midrule

CNNSpot \cite{wang2020cnnspot} & \cmark & \xmark & \xmark & \xmark & \xmark & 362,000 & 362,000 \\
CIFake \cite{bird2023cifake} & \xmark & \cmark & \xmark & \xmark & \xmark & 60,000 & 60,000 \\
Synthbuster \cite{bammey2023synthbuster} & \xmark & \cmark & \xmark & \xmark & \xmark & 1,000 & 9,000 \\
GenImage \cite{zhu2023genimage} & \cmark & \cmark & \xmark & \xmark & \xmark & 1,331,167 & 1,350,000 \\
ImagiNet \cite{boychev2024imaginet} & \cmark & \cmark & \xmark & \xmark & \xmark & 100,000 & 100,000 \\
Chameleon \cite{yan2024aide} & \xmark & \cmark & \xmark & \xmark & \xmark & N/A & N/A \\
WildFake \cite{hong2024wildfake} & \cmark & \cmark & \xmark & \xmark & \xmark & varied & varied \\
MS COCOAI \cite{roy2025mscocoai} & \xmark & \cmark & \cmark & \xmark & \xmark & 16,000 & 80,000 \\
GIM \cite{gim2024} & \xmark & \cmark & \cmark & \cmark & \xmark & $\sim$1,000,000 & $\sim$1,000,000 \\
TGIF2 \cite{mareen2026tgif2} & \xmark & \cmark & \cmark & \cmark & \xmark & 3,124 & 271,788 \\
Semi-Truths \cite{pal2024semitruths} & \xmark & \cmark & \cmark & \cmark & \xmark & 27,600 & 1,472,700 \\
BBC-PAIR \cite{costanzino2025radar} & \xmark & \cmark & \cmark & \cmark & \xmark & 15,100 & 151,000 \\
SAGI \cite{giakoumoglou2025sagi} & \xmark & \cmark & \cmark & \cmark & \xmark & 78,684 & 95,839 \\
OpenSDI \cite{wang2025opensdi} & \xmark & \cmark & \xmark & \cmark & \xmark & 150,000 & 150,000 \\

\midrule
FakeFlickr [ours] & \xmark & \cmark & \cmark & \cmark & \cmark & 31,783 & 349,613 \\

\bottomrule
\end{tabular}%
}
\caption{Overview of AI-generated image detection datasets.}
\label{tab:datasets_overview}
\end{table*}

\subsubsection{Contribution}

The main contribution of this paper is threefold.
\begin{itemize}
\item We introduce FakeFlickr, a benchmark of 349,613 fully generated or locally edited images with three properties that existing datasets do not jointly satisfy.
\begin{itemize}
    \item First, a \textit{paired design}: every synthetic image shares its semantic source, the same five captions, with a real Flickr30k photo~\cite{young2014image}. This allows analyses impossible in unpaired benchmarks: separating the response to generation artifacts from scene content, and measuring artifact transfer across generators on identical scenes. The analysis of paired design and influence of the correlation between content and label is presented in Appendix~\ref{sec:paired_design}.
    \item Second, FakeFlickr is the first benchmark to systematically study \textit{recursive generative inpainting}: inpainting of images that are already AI-generated. Every edit, made with two editors (FLUX.1-Fill and SDXL-Inpainting), comes with its exact unedited base, real or synthetic. This shows whether local detectors rely on the editor's fingerprint or on the inconsistency introduced by the edit.
    \item Third, it includes \textit{distilled few-step samplers} (SDXL Turbo, Z-Image Turbo), an under-evaluated generator class.
\end{itemize}
\item These three axes turn detection from a binary task into a structured taxonomy of manipulation difficulty under a controlled design.
\item We evaluate twelve detectors under a controlled protocol (balanced paired test sets, format-equalized inputs, fixed thresholds, and threshold-free AUC/AP). In-distribution full-image detection is nearly saturated, cross-generator transfer is limited mainly by calibration rather than ranking, zero-shot detection degrades on modern generators, and recursive generative inpainting remains hard, especially across editors.
\end{itemize}

\section*{Dataset Construction}
\label{sec:dataset_construction}

\begin{figure}[!t]
    \centering
    \begin{subfigure}[b]{0.325\columnwidth}
        \centering
        \includegraphics[width=\textwidth]{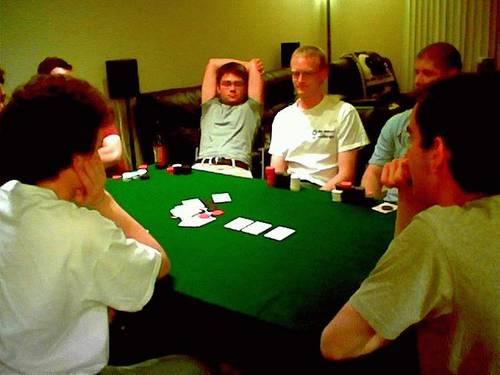}
        \caption{Real (Flickr30k)}
        \label{fig:sample_real}
    \end{subfigure}
    \hfill
    \begin{subfigure}[b]{0.325\columnwidth}
        \centering
        \includegraphics[width=\textwidth]{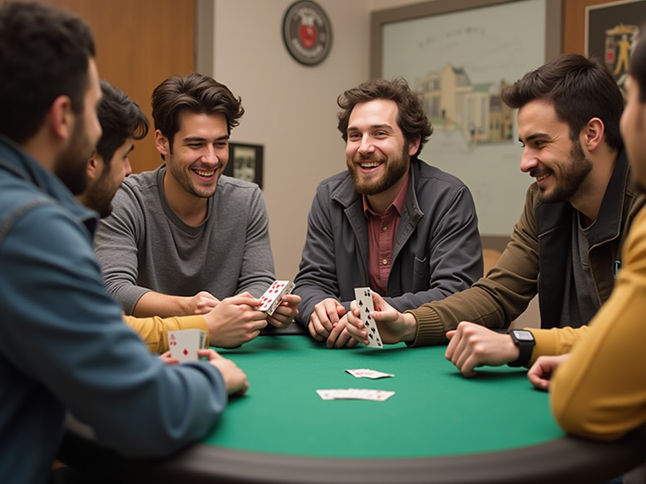}
        \caption{FLUX.1-dev}
        \label{fig:sample_flux_dev}
    \end{subfigure}
    \hfill
    \begin{subfigure}[b]{0.325\columnwidth}
        \centering
        \includegraphics[width=\textwidth]{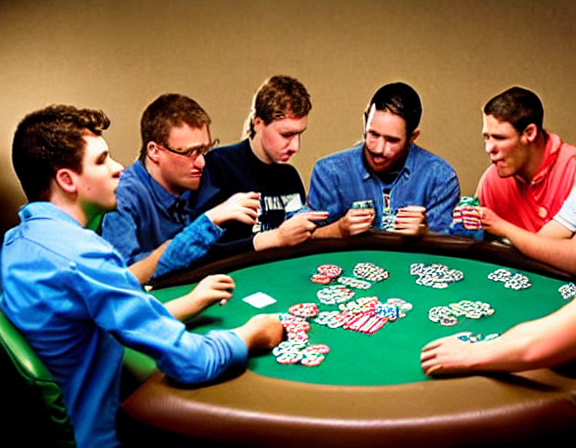}
        \caption{SD 1.5}
        \label{fig:sample_sd_1_5}
    \end{subfigure}
    
    \vspace{0.3em}
    
    \begin{subfigure}[b]{0.325\columnwidth}
        \centering
        \includegraphics[width=\textwidth]{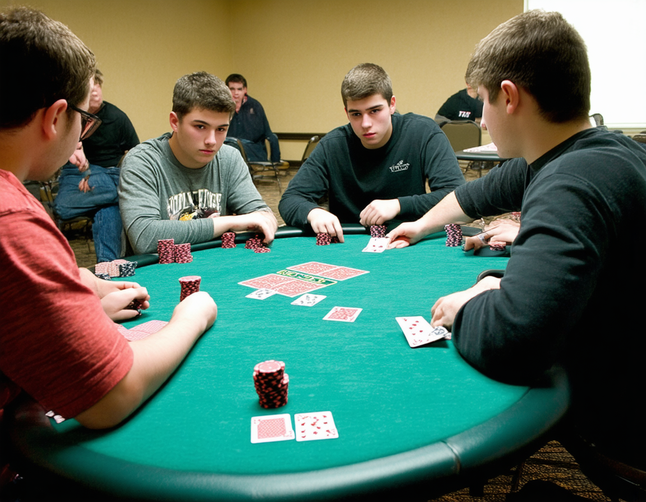}
        \caption{SD 3.5 Large}
        \label{fig:sample_sd_3_5}
    \end{subfigure}
    \hfill
    \begin{subfigure}[b]{0.325\columnwidth}
        \centering
        \includegraphics[width=\textwidth]{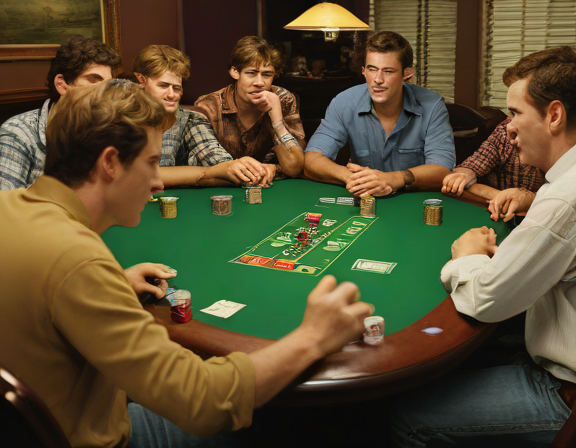}
        \caption{SDXL Turbo}
        \label{fig:sample_sdxl_turbo}
    \end{subfigure}
    \hfill
    \begin{subfigure}[b]{0.325\columnwidth}
        \centering
        \includegraphics[width=\textwidth]{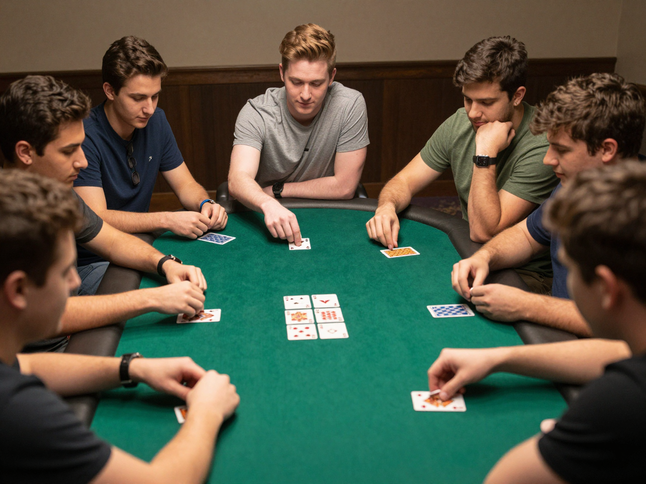}
        \caption{Z-Image Turbo}
        \label{fig:sample_z_image_turbo}
    \end{subfigure}
    
    \vspace{0.3em}
    
    \begin{subfigure}[b]{0.325\columnwidth}
        \centering
        \includegraphics[width=\textwidth]{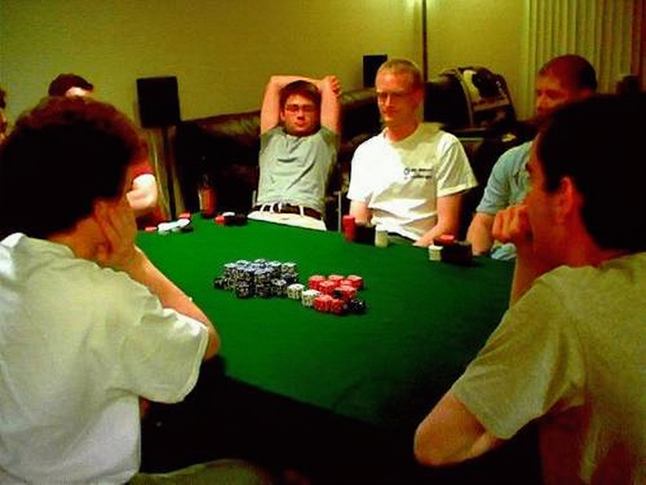}
        \caption{Flux Fill $\to$ Real}
        \label{fig:sample_fill_real}
    \end{subfigure}
    \hfill
    \begin{subfigure}[b]{0.325\columnwidth}
        \centering
        \includegraphics[width=\textwidth]{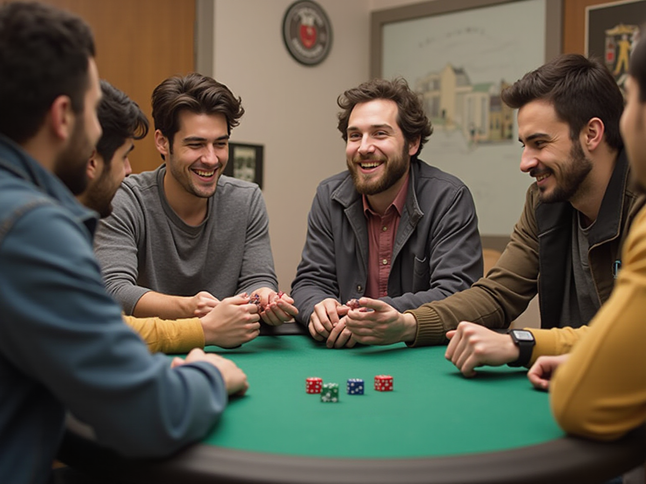}
        \caption{Flux Fill $\to$ FLUX}
        \label{fig:sample_fill_flux}
    \end{subfigure}
    \hfill
    \begin{subfigure}[b]{0.325\columnwidth}
        \centering
        \includegraphics[width=\textwidth]{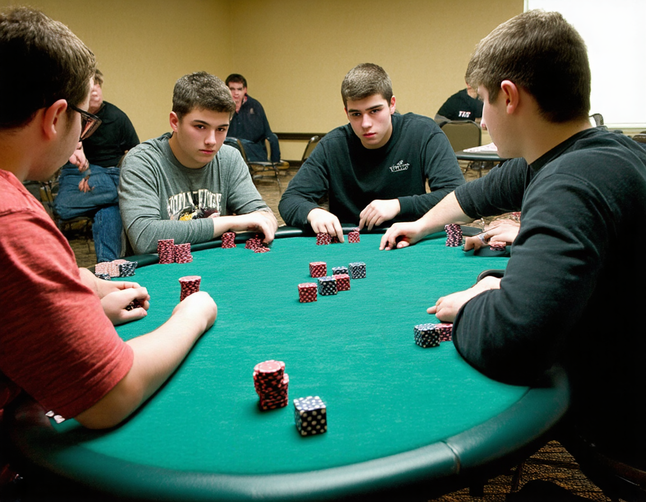}
        \caption{Flux Fill $\to$ SD 3.5}
        \label{fig:sample_fill_sd35}
    \end{subfigure}

    \vspace{0.3em}

    \begin{subfigure}[b]{0.325\columnwidth}
        \centering
        \includegraphics[width=\textwidth]{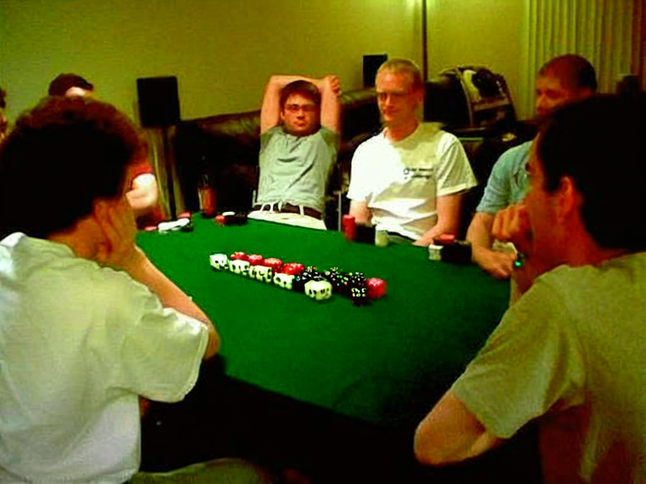}
        \caption{SDXL $\to$ Real}
        \label{fig:sample_sdxl_real}
    \end{subfigure}
    \hfill
    \begin{subfigure}[b]{0.325\columnwidth}
        \centering
        \includegraphics[width=\textwidth]{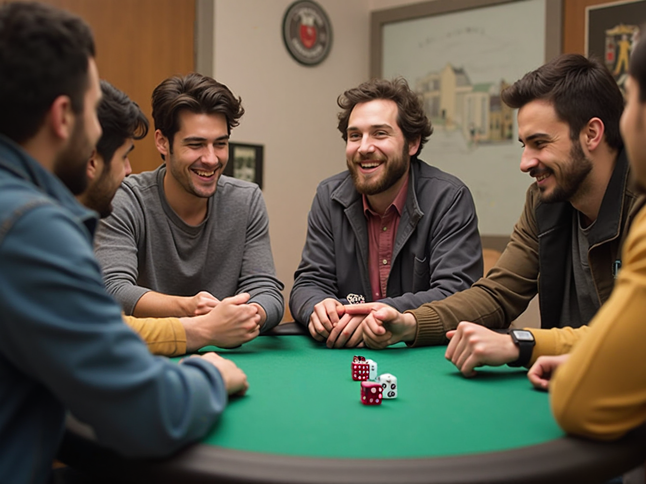}
        \caption{SDXL $\to$ FLUX}
        \label{fig:sample_sdxl_flux}
    \end{subfigure}
    \hfill
    \begin{subfigure}[b]{0.325\columnwidth}
        \centering
        \includegraphics[width=\textwidth]{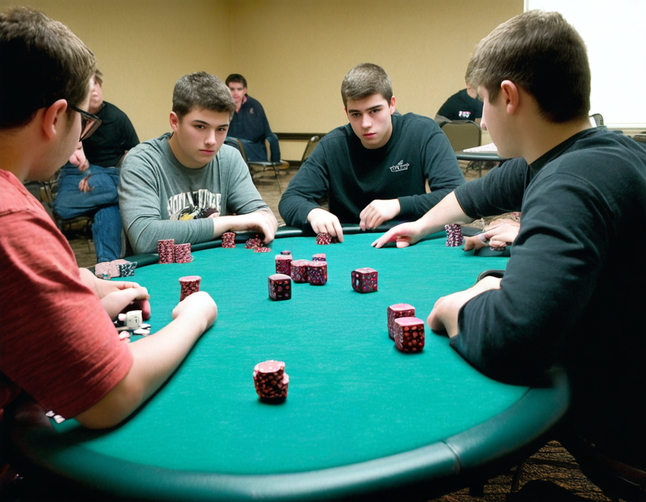}
        \caption{SDXL $\to$ SD 3.5}
        \label{fig:sample_sdxl_sd35}
    \end{subfigure}
    \caption{Visual examples of the image variants in the FakeFlickr dataset, based on a single sample image scene. The first and second rows contain the original real photograph and five fully generated fakes from diverse architecture families. The third and fourth rows show the corresponding locally inpainted and recursive generative inpainting variants produced by Flux Fill and SDXL-Inpainting, resp. with the same masks and phrases. The original caption was ``A group of friends playing cards and trying to bluff each other into making a terrible mistake.''; in the inpainting variants, ``cards'' is replaced with ``dice''.}
    \label{fig:dataset_samples}
\end{figure}

FakeFlickr consists of 349,613 images, partitioned into 11 distinct subsets (image variants) of 31,783 images each, and is constructed based on the Flickr30k dataset~\cite{young2014image}. We use the train, validation, and test splits from a popular extension --- Flickr30k Entities~\cite{plummer2015flickr30k} --- to facilitate standardized evaluation and prevent semantic leakage. Every synthetic image in FakeFlickr is paired with its corresponding real photograph via a shared image identifier, so that only the generation process varies while the semantic content remains consistent. Fig.~\ref{fig:dataset_samples} shows sample images. 

\subsubsection{Fully-Generated Images Pipeline}
\label{sub:fully_generated_images_pipeline}

To construct the first five Text-to-Image (T2I) subsets of the benchmark, we generate five full-image synthetic mirrors (Fig.~\ref{fig:dataset_samples}b--\ref{fig:dataset_samples}f) for every photograph in Flickr30k (Fig.~\ref{fig:sample_real}). We utilize five SOTA generative models spanning diverse architecture families: FLUX.1-dev (flow matching), Stable Diffusion (SD) 1.5 (Latent Diffusion/U-Net), SD 3.5 Large (MMDiT), and two distilled models, SDXL Turbo and Z-Image Turbo. This diversity in model architectures aligns with the findings of \citet{renHowWellAre2026} that detector performance varies significantly across generator architectures.

Generations are performed at high resolution using aspect-ratio-aware bucketing: each model's native resolution is scaled to match the original photograph's aspect ratio, preserving standard photographic compositions (e.g., 1:1, 4:3, 3:2). Sampling hyperparameters (steps, guidance scale) follow common practice for each model and are listed in full in Table~\ref{tab:generation_hyperparams} in Appendix~\ref{sec:generation_hyperparameters}. Each T2I model receives the prompt ``A realistic photo matching these descriptions:'' followed by the five Flickr30k captions of the photograph. Each generation uses a deterministic seed, recorded per image in the released generation logs, to ensure reproducibility.

\subsubsection{Inpainting Pipeline}
\label{sub:inpainting_pipeline}

\begin{figure}[t]
    \centering
    \includegraphics[width=\columnwidth]{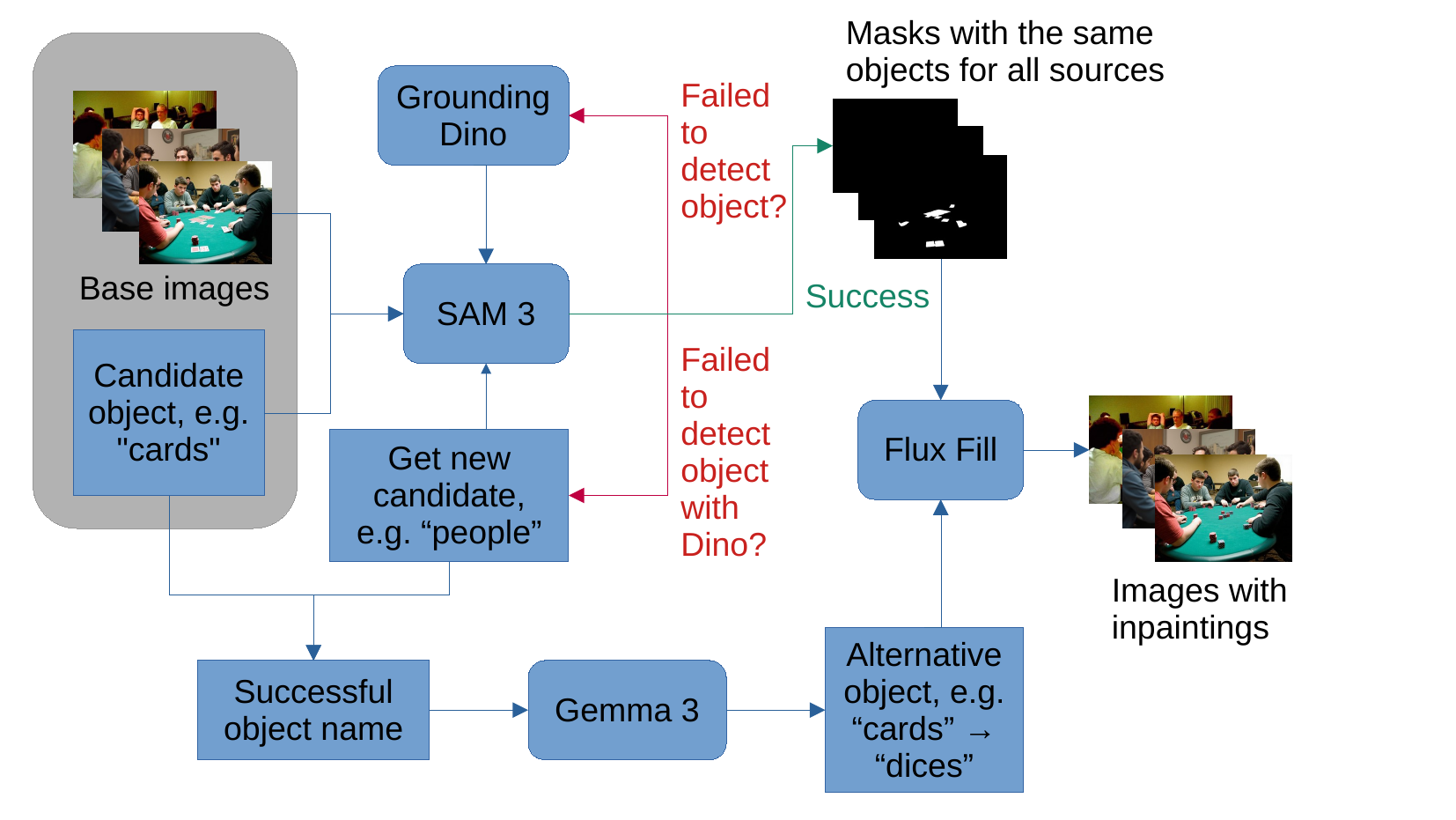}
    \caption{Overview of the inpainting pipeline in FakeFlickr.}
    \label{fig:inpainting_pipeline}
\end{figure}

Besides the fully generated images, FakeFlickr contains a semantic inpainting track designed to evaluate local manipulation detection (Fig.~\ref{fig:inpainting_pipeline}). Unlike previous benchmarks that use random shapes or simple objects, our pipeline leverages the rich entity-level annotations of Flickr30k. For each image, we select a specific entity from the image annotation that is present in all three base images --- real (Fig.~\ref{fig:dataset_samples}~(a)), FLUX.1-dev (Fig.~\ref{fig:dataset_samples}~(b)), and SD 3.5 Large (Fig.~\ref{fig:dataset_samples}~(d)), which is then masked (e.g., ``cards'' in Fig.~\ref{fig:inpainting_pipeline}).

To ensure semantic coherence in the modified scene, we employ Gemma 3 12B to rewrite the original caption phrase describing the entity into a plausible alternative (e.g., ``cards'' $\to$ ``dice''). The final inpainting is performed using FLUX.1-Fill-dev (hyperparameters listed in Table~\ref{tab:generation_hyperparams} in Appendix~\ref{sec:generation_hyperparameters}), taking the original (or synthetic) image, the mask, and the new prompt as input. To provide sufficient resolution for the inpainting model, we resize the real images to the target resolution using Lanczos interpolation. To test whether conclusions depend on the editor, every edit is repeated with a second, U-Net-based editor, SDXL-Inpainting~\cite{podell2023sdxl} (25 steps, guidance 8.0, strength 0.99), with the same masks and replacement phrases.

Neither editor pastes the original pixels back: both decode the full image, so pixels outside the mask also change slightly (PSNR outside the mask 31--34\,dB for FLUX.1-Fill and 27--31\,dB for SDXL-Inpainting). The median mask covers 15--17\% of the image. In a CLIP audit of the edited region, the new phrase matches better than the original one in 64--72\% of FLUX.1-Fill edits and 68--71\% of SDXL-Inpainting edits, compared with 18--23\% for the unedited base.

\subsubsection{Recursive Generative Inpainting} In addition to inpainting real images, we extend the manipulation pipeline to synthetic backgrounds, enabling the systematic study of \textit{recursive generative inpainting}. This results in three inpainting variants per editor: \textit{Flux Fill $\to$ Real Rescaled} (Fig.~\ref{fig:dataset_samples}~(g)), \textit{Flux Fill $\to$ FLUX.1-dev} (Fig.~\ref{fig:dataset_samples}~(h)), and \textit{Flux Fill $\to$ SD~3.5~Large} (Fig.~\ref{fig:dataset_samples}~(i)), and the corresponding three SDXL-Inpainting variants. Throughout the paper, \textit{recursive} denotes exactly one additional generative stage (a local edit of a fully generated image); deeper recursion is not evaluated. This cross-model framework tests whether detectors can identify localized manipulations in images whose content is already globally synthetic, and how forgery artifacts propagate across successive generative stages.

\section*{Dataset Analysis}

\subsubsection{Dataset Quality and Generation Metrics}

To quantify the visual quality and semantic fidelity of the synthesized images in FakeFlickr, we evaluated the dataset using several established metrics: Contrastive Language-Image Pretraining (CLIP) score~\cite{hesselCLIPScoreReferencefreeEvaluation2022} for text-image alignment, Multi-scale Image Quality Transformer (MUSIQ) metric~\cite{ke2021musiq} for reference-free aesthetic quality estimation, Human Preference Score v2 (HPSv2)~\cite{wu2023human} for human preference alignment, and Fr\'{e}chet Inception Distance (FID) for distribution-level realism. For inpainting variants, we additionally report Structural Similarity (SSIM) and Learned Perceptual Image Patch Similarity (LPIPS) between each full edited image and its exact base image, to measure how much the edit changes the image. The results are summarized in Table~\ref{tab:quality_metrics} in Appendix~\ref{sec:quality}. Additionally, an analysis of the averaged 2D Fourier magnitude spectra of all subsets is provided in Fig.~\ref{fig:frequency_analysis} in Appendix~\ref{sec:frequency_analysis}.

Among the evaluated full-image models, Stable Diffusion 3.5 Large consistently achieves the highest overall scores, demonstrating the best text-image alignment (CLIP: 31.34), highest HPSv2 (0.288), and the lowest FID (16.92). Interestingly, in terms of the MUSIQ metric, both SD 3.5 Large (71.99) and the distilled SDXL Turbo model (72.85) exceed the score of the real images (70.78), despite SDXL Turbo lagging slightly in text alignment and FID. FLUX.1-dev, despite its advanced architecture, shows lower aesthetic scores in our pipeline, which may stem from the zero-shot application of complex multi-sentence Flickr30k prompts without specialized prompt engineering.

The \textit{Real Rescaled} images show a drop in the MUSIQ score (59.28) relative to the original real images due to upsampling artifacts. Applying Flux Fill inpainting consistently lowers the MUSIQ score of the underlying background, yet the decrease is marginal in every case: from 59.28 to 58.69 for \textit{Real Rescaled}, from 65.96 to 64.91 for FLUX.1-dev, and from 71.99 to 71.52 for Stable Diffusion 3.5 Large. This indicates that recursive generative inpainting introduces only a negligible aesthetic degradation, with the overall quality of the manipulated image remaining anchored to that of its background. Furthermore, in terms of distortion metrics, applying Flux Fill to FLUX.1-dev backgrounds yields the highest structural similarity (SSIM: 0.845), while inpainting over real rescaled images achieves the best perceptual similarity (LPIPS: 0.152). SDXL-Inpainting preserves its base less faithfully (SSIM 0.71--0.79, LPIPS 0.18--0.20), in line with its larger changes outside the mask. Its effect on MUSIQ goes in both directions (59.28 $\to$ 60.96 on Real Rescaled, 65.96 $\to$ 66.07 on FLUX.1-dev, 71.99 $\to$ 70.97 on SD~3.5 Large), and its text alignment is close to that of FLUX.1-Fill (CLIP 28.92--30.14), so for both editors the quality of an edited image stays anchored to that of its background.

\begin{table*}[t]
\centering
\setlength{\tabcolsep}{2.2pt}
{\small
\begin{tabular}{l ccc ccc ccc ccc ccc}
\toprule
& \multicolumn{3}{c}{FLUX.1-dev} & \multicolumn{3}{c}{SD 1.5} & \multicolumn{3}{c}{SD 3.5 Large} & \multicolumn{3}{c}{SDXL Turbo} & \multicolumn{3}{c}{Z-Image Turbo} \\
\cmidrule(lr){2-4}\cmidrule(lr){5-7}\cmidrule(lr){8-10}\cmidrule(lr){11-13}\cmidrule(lr){14-16}
Detector & Acc & AUC & AP & Acc & AUC & AP & Acc & AUC & AP & Acc & AUC & AP & Acc & AUC & AP \\
\midrule
ResNet50 & 92.8 & 98.2 & 98.2 & 94.7 & 98.7 & 98.7 & 91.9 & 98.1 & 98.1 & 96.5 & 99.5 & 99.5 & 93.2 & 98.1 & 98.1 \\
CLIP & \textbf{98.6} & \textbf{99.9} & \textbf{99.9} & \textbf{99.2} & \textbf{100.0} & \textbf{100.0} & \textbf{99.3} & \textbf{100.0} & \textbf{100.0} & \textbf{99.8} & \textbf{100.0} & \textbf{100.0} & \textbf{99.4} & \textbf{100.0} & \textbf{100.0} \\
LOTA (T) & 96.0 & 99.0 & 99.1 & 93.6 & 98.3 & 98.3 & 93.3 & 97.7 & 97.9 & 91.8 & 97.0 & 97.2 & 95.8 & 99.1 & 99.1 \\
UFD (T) & 65.6 & 96.1 & 95.8 & 93.7 & 99.7 & 99.8 & 73.7 & 97.0 & 96.8 & 94.6 & 99.9 & 99.9 & 71.7 & 97.8 & 97.8 \\
UFD (ZS) & 51.1 & 83.0 & 82.2 & 56.9 & 93.1 & 93.1 & 50.6 & 80.6 & 79.1 & 51.4 & 82.9 & 82.1 & 51.3 & 82.1 & 81.9 \\
CommFor (ZS) & 73.1 & 88.1 & 89.9 & 98.5 & 99.9 & 99.9 & 69.4 & 85.6 & 87.3 & 92.8 & 98.9 & 98.9 & 57.5 & 75.4 & 76.3 \\
AeroBlade (ZS) & 77.4 & 84.9 & 84.6 & 66.3 & 73.9 & 71.6 & 68.5 & 74.4 & 73.9 & 76.9 & 83.7 & 78.9 & 70.2 & 76.9 & 73.2 \\
DistilDIRE (ZS) & 50.0 & 31.8 & 38.0 & 50.2 & 39.7 & 42.9 & 50.2 & 43.9 & 46.3 & 50.3 & 50.6 & 46.6 & 50.3 & 37.3 & 40.4 \\
AIDE (ZS) & 71.1 & 96.6 & 94.9 & 86.9 & 98.2 & 97.6 & 57.6 & 93.3 & 89.6 & 59.7 & 90.8 & 88.2 & 63.7 & 94.7 & 92.2 \\
FreqNet (ZS) & 50.0 & 46.4 & 45.8 & 50.0 & 46.8 & 47.4 & 50.0 & 53.7 & 51.3 & 50.0 & 57.1 & 53.5 & 50.0 & 48.5 & 48.3 \\
NPR (ZS) & 49.3 & 26.0 & 38.3 & 50.1 & 58.2 & 56.6 & 49.6 & 37.7 & 42.6 & 49.2 & 22.0 & 37.0 & 49.3 & 24.9 & 39.2 \\
\bottomrule
\end{tabular}
}
\caption{Baseline full-image detection accuracy (Acc, \%) with 0.5 decision threshold and threshold-free ROC-AUC and AP (\%) on a balanced test set of 1{,}000 real and 1{,}000 fake images from the Flickr30k Entities test split.
Zero-shot detectors are evaluated on format-equalized (JPEG~q90) images to remove the file-format confound. AeroBlade, a training-free distance-based method with no natural probability scale, instead uses a single global threshold calibrated once on the held-out validation split and applied unchanged to the test split. (T): trained; (ZS): zero-shot. The best result in each column is bolded.
}
\label{tab:full_image_baselines}
\end{table*}
\begin{table}[t]
\centering
\setlength{\tabcolsep}{1.1pt}
{\small
\par\smallskip{\small ResNet50}\par
\begin{tabular}{l c c c c c | c c c}
\toprule
Train $\backslash$ Test & FLUX & SD 1.5 & SD 3.5 & SDXL & Z-Img & Avg. & AUC & AP \\
\midrule
FLUX.1-dev    & \textbf{92.8} & 61.7 & 79.0 & 80.0 & 82.8 & 75.9 & 85.5 & 85.3 \\
SD 1.5        & 55.4 & \textbf{94.7} & 62.7 & 69.3 & 58.5 & 61.5 & 78.6 & 77.0 \\
SD 3.5 L  & 78.1 & 70.6 & \textbf{91.9} & 68.0 & 80.2 & 74.2 & 84.2 & 84.7 \\
SDXL Turbo    & 64.8 & 60.2 & 56.0 & \textbf{96.5} & 65.3 & 61.6 & 79.2 & 79.3 \\
Z-Img Turbo & 78.3 & 63.8 & 77.6 & 73.5 & \textbf{93.2} & 73.3 & 86.5 & 86.0 \\
\bottomrule
\end{tabular}

\par\smallskip{\small CLIP ViT-B/32}\par
\begin{tabular}{l c c c c c | c c c}
\toprule
Train $\backslash$ Test & FLUX & SD 1.5 & SD 3.5 & SDXL & Z-Img & Avg. & AUC & AP \\
\midrule
FLUX.1-dev    & \textbf{98.6} & 64.6 & 98.0 & 90.1 & 97.8 & 87.6 & 96.3 & 96.4 \\
SD 1.5        & 58.6 & \textbf{99.2} & 66.8 & 95.4 & 61.6 & 70.6 & 93.4 & 92.7 \\
SD 3.5 L  & 94.1 & 65.6 & \textbf{99.3} & 86.0 & 98.0 & 85.9 & 97.4 & 97.3 \\
SDXL Turbo    & 68.5 & 73.6 & 69.7 & \textbf{99.8} & 72.4 & 71.0 & 96.7 & 96.8 \\
Z-Img Turbo & 92.0 & 58.7 & 96.4 & 82.5 & \textbf{99.4} & 82.4 & 96.6 & 96.5 \\
\bottomrule
\end{tabular}

\par\smallskip{\small LOTA}\par
\begin{tabular}{l c c c c c | c c c}
\toprule
Train $\backslash$ Test & FLUX & SD 1.5 & SD 3.5 & SDXL & Z-Img & Avg. & AUC & AP \\
\midrule
FLUX.1-dev    & \textbf{96.0} & 88.6 & 89.8 & 90.0 & 95.9 & 91.1 & 96.7 & 96.5 \\
SD 1.5        & 96.0 & \textbf{93.6} & 91.1 & 90.6 & 95.9 & 93.4 & 98.2 & 98.3 \\
SD 3.5 L  & 96.5 & 89.2 & \textbf{93.3} & 91.2 & 96.2 & 93.3 & 97.9 & 98.1 \\
SDXL Turbo    & 94.1 & 84.0 & 89.0 & \textbf{91.8} & 93.9 & 90.3 & 95.7 & 95.4 \\
Z-Img Turbo & 94.8 & 83.5 & 88.4 & 87.8 & \textbf{95.8} & 88.6 & 96.4 & 96.1 \\
\bottomrule
\end{tabular}

\par\smallskip{\small UFD}\par
\begin{tabular}{l c c c c c | c c c}
\toprule
Train $\backslash$ Test & FLUX & SD 1.5 & SD 3.5 & SDXL & Z-Img & Avg. & AUC & AP \\
\midrule
FLUX.1-dev    & \textbf{65.6} & 64.3 & 65.7 & 88.8 & 72.5 & 72.8 & 96.8 & 96.7 \\
SD 1.5        & 61.4 & \textbf{93.7} & 65.1 & 87.7 & 65.2 & 69.8 & 97.1 & 97.0 \\
SD 3.5 L  & 68.3 & 69.2 & \textbf{73.7} & 86.5 & 71.4 & 73.8 & 95.8 & 95.8 \\
SDXL Turbo    & 62.1 & 77.5 & 64.9 & \textbf{94.6} & 70.7 & 68.8 & 97.5 & 97.5 \\
Z-Img Turbo & 63.1 & 61.7 & 61.5 & 78.9 & \textbf{71.7} & 66.3 & 95.9 & 95.9 \\
\bottomrule
\end{tabular}
}
\caption{Cross-generator accuracy (\%).
Rows: training source; columns: test source; diagonal: in-distribution (\textbf{bolded}). Avg.\ is the mean of the off-diagonal entries; AUC and AP are the corresponding off-diagonal means of the threshold-free metrics (full AUC/AP matrices are presented in Tables~\ref{tab:cross_auc} and~\ref{tab:cross_ap} in Appendix~\ref{sec:cross_auc_ap}).
}
\label{tab:cross_resnet}
\end{table}

\section*{Baseline Evaluation}

\subsubsection{Full-Image Detection}

For full-image (T2I) detection baselines, we evaluated detectors spanning different generations of synthetic-image forensics: ResNet50, CLIP ViT-B/32 (frozen, MLP head), Bit-Planes Guided AI-Generated Image Detection (LOTA)~\cite{Wang_2025_ICCV}, Universal Fake Detect (UFD)~\cite{ojha2023fakedetect}, Community Forensics (CommFor)~\cite{Park_2025_CVPR}, AeroBlade~\cite{ricker2024aeroblade}, DistilDIRE~\cite{lim2024distildire}, AIDE~\cite{yan2024aide}, FreqNet~\cite{tan2024frequencyaware}, NPR~\cite{tan2023rethinking}, TruFor~\cite{guillaro2023trufor}, and FakeShield~\cite{xuFakeShieldExplainableImage2025}.
\begin{itemize}
    \item ResNet50 and CLIP are general baselines in this context,
    \item UFD and CommFor are \textit{generalization-oriented detectors} that build on large-scale pretrained representations or broad generator diversity to transfer across unseen generators, 
    \item AeroBlade and DistilDIRE represent \textit{generation-process-aware detectors} based on diffusion reconstruction error, 
    \item LOTA and AIDE exploit \textit{low-level noise and hybrid-feature cues} (bit-plane noise; combined frequency, noise, and semantic experts), 
    \item FreqNet and NPR are \textit{frequency and structural artifact detectors} from the GAN era, covering earlier detector generations, 
    \item TruFor and FakeShield represent \textit{forensic localization} methods, which are designed to localize manipulated regions and output tampering masks rather than a whole-image real-vs-fake decision, and are therefore evaluated separately in the recursive generative inpainting setting, giving broader coverage of detector families. 
\end{itemize}    
    A brief characterization of all detectors is presented in Appendix~\ref{sec:detectors}.

For ResNet50, CLIP, LOTA, and UFD (Trained), models were fine-tuned specifically to distinguish each generator's output from the real images (diagonal evaluation: trained on generator $X$ vs real, tested on generator $X$ vs real). UFD was additionally run in a zero-shot setting. Training hyperparameters for all fine-tuned and trained detectors (ResNet50, CLIP, UFD, LOTA, TruFor) are listed in Appendix~\ref{sec:training}.

\textit{Metrics.} Besides accuracy at a fixed threshold, all tables report threshold-free ROC-AUC and average precision (AP), computed from the same per-image scores, so that ranking ability (AUC/AP) and calibration (accuracy at a fixed threshold) can be told apart. Accuracy, AUC, AP, F1, and mIoU are given in \% throughout. Trained detectors are evaluated on the original files and zero-shot detectors on format-equalized (JPEG~q90) inputs; AUC and AP need no threshold and hence no calibration, AeroBlade included. Unless stated otherwise, each result comes from a single training run. For ResNet50, three seeds give a standard deviation of 0.1~pp AUC on the diagonal of Table~\ref{tab:cross_resnet} and 0.5~pp AUC off the diagonal, far below the differences discussed below.

As shown in Table~\ref{tab:full_image_baselines}, supervised models trained specifically for a given generator perform exceptionally well, with CLIP-based representations nearly saturating the metric (above 98\% accuracy for all generators). 

The zero-shot detectors, evaluated at a fixed decision threshold of 0.5 on format-equalized images, present a more nuanced picture. Zero-shot UFD collapses to near-chance accuracy at this threshold (50.6--56.9\%). Its scores nevertheless remain discriminative (average precision 79--93\%), revealing severe miscalibration out of the box: it classifies almost every image as real unless the threshold is tuned on the target data. The zero-shot CommFor model, trained on a far larger diversity of generators, calibrates much better without tuning, achieving high accuracy on SD 1.5 (98.5\%) and SDXL Turbo (92.8\%), though it still deteriorates markedly on newer architectures (73.1\% on FLUX.1-dev, 69.4\% on SD 3.5 Large, 57.5\% on Z-Image Turbo). Both trends highlight the risk of zero-shot detectors failing on out-of-distribution, high-quality novel generators. 

Finally, fine-tuning UFD on the target generators lifts its accuracy to 65.6--94.6\%; since its average precision is uniformly high (95.8--99.9\%), the remaining gap at the 0.5 threshold shows that fine-tuning the linear head only partially corrects the calibration.

Zero-shot AIDE, AeroBlade, DistilDIRE, FreqNet, and NPR reveal further vulnerabilities: AIDE (using its SD~1.4-trained checkpoint) retains strong accuracy only on the training-adjacent SD~1.5 (86.9\%) and degrades sharply on newer generators (57.6--71.1\%), although its high average precision (88--98\%) indicates that, like UFD, this is largely a calibration rather than a separability failure; AeroBlade reaches moderate performance (up to 77.4\% on FLUX.1-dev) but is inconsistent across models.

DistilDIRE, FreqNet, and NPR fail to generalize to FakeFlickr entirely, hovering around 50\% accuracy (random guess) across all generators.
The failures are systematic:
FreqNet and NPR label almost every image \textit{real} (the artifact they search for is simply absent), whereas DistilDIRE labels almost every image \textit{fake} and its scores rank below chance (ROC-AUC~$\approx 41$).
These detectors are tuned to generator families that FakeFlickr does not contain: FreqNet and NPR were trained on ProGAN outputs and rely on artifacts characteristic of GAN upsampling, whereas every FakeFlickr generator is a latent-diffusion, flow-matching, or distilled model whose decoders do not leave these signatures. On the ProGAN test set of \citet{wang2020cnnspot}, the same checkpoints reproduce their reported accuracy (99.6\% and 99.8\%), confirming a genuine GAN-to-diffusion generalization gap rather than a broken evaluation.

The reconstruction-based detectors fail for an analogous reason: DistilDIRE scores an image by the error of reconstructing it with an ImageNet-trained diffusion model, and AeroBlade with the autoencoders of 
Stable Diffusion
and Kandinsky, so their signal depends on a close match between the reference model and the generator under test. 
Notably, AeroBlade's ranking is the \textit{opposite} of what this mechanism predicts: SD~1.5, whose autoencoder it uses as a reference, is its hardest target (66.3\%), while FLUX.1-dev, built on an incompatible autoencoder, is its easiest (77.4\%). A likely cause is the JPEG re-encoding of format equalization --- a known failure mode of reconstruction-based detection~\cite{ricker2024aeroblade} --- which weakens the autoencoder-specific signature, leaving a score that mainly reflects fine texture: smooth outputs (FLUX.1-dev, distilled models) reconstruct easily and are flagged, whereas SD~1.5's grainy outputs resemble real 
photographs.

\subsubsection{Cross-Generator Generalization}

A central deployment question is whether a detector trained on one generator detects fakes from unseen ones. We train four models (ResNet50, CLIP, LOTA, and UFD) on a single generator and test on all five; Table~\ref{tab:cross_resnet} presents the full accuracy matrices.

The results reveal a clear hierarchy: ResNet50 exhibits the poorest transfer (mean accuracy: 69.3\%), with particularly severe drops when training on SD~1.5 or SDXL~Turbo and testing on other generators. This confirms that low-level CNN features tend to overfit to generator-specific artifacts.

CLIP features improve cross-generator transfer substantially (mean accuracy: 79.5\%), and transfer is higher among the flow-matching models (FLUX.1-dev, SD~3.5~Large, Z-Image~Turbo) than between them and the U-Net models (SD~1.5, SDXL~Turbo). However, architecture co-varies with native resolution in our setup (long side 1024--2048\,px vs.\ 512--768\,px), so this pattern may reflect resampling rather than architecture. We therefore repeated the experiment with 224-px crops taken at native resolution, with each fake JPEG-compressed like its paired real photograph (Tables~\ref{tab:res_control} and~\ref{tab:cross_rescontrol} in Appendix~\ref{sec:cross_auc_ap}). The gap between within-family and cross-family transfer then falls from 5.5 to 1.4 AUC points for CLIP (10.1 to 5.5 for ResNet50), so we do not interpret the clustering as an architecture signature. Interestingly, detectors trained on FLUX.1-dev and SD 3.5 Large transfer well to SDXL-Turbo images while the reverse is not true, suggesting that generation quality also plays a role in cross-generator transfer.

Low cross-generator accuracy is mostly a calibration rather than a ranking problem. Off the diagonal, CLIP reaches AUC 93--97 per training source but accuracy of only 71--88\%, and UFD AUC 96--98 but accuracy 66--74\%. Under the resolution control (Tables~\ref{tab:res_control} and~\ref{tab:cross_rescontrol} in Appendix~\ref{sec:cross_auc_ap}), CLIP ranks fakes from unseen generators almost perfectly (off-diagonal AUC 98.1), yet its threshold still does not transfer (off-diagonal accuracy 82\% vs.\ 99\% on the diagonal).

LOTA achieves the strongest cross-generator transfer (mean accuracy: 91.3\%), with all entries remaining above 83\%. Its off-diagonal accuracy is close to its in-distribution accuracy (94.1\%), i.e., both its ranking and its threshold transfer.

The trained UFD model transfers only weakly at the fixed 0.5 threshold (mean accuracy: 70.3\%), on par with ResNet50 and behind CLIP and LOTA. Although its ranking ability remains high across generators (average precision $> 93\%$ in every cell), its calibration does not survive the generator shift.

\begin{table*}[t]
\centering
\setlength{\tabcolsep}{3pt}
{\small
\begin{tabular}{l ccc ccc ccc ccc}
\toprule
& \multicolumn{3}{c}{ResNet50} & \multicolumn{3}{c}{CLIP} & \multicolumn{3}{c}{LOTA} & \multicolumn{3}{c}{UFD} \\
\cmidrule(lr){2-4}\cmidrule(lr){5-7}\cmidrule(lr){8-10}\cmidrule(lr){11-13}
Inpainted variant (vs.\ its base) & Acc & AUC & AP & Acc & AUC & AP & Acc & AUC & AP & Acc & AUC & AP \\
\midrule
Flux Fill $\to$ Real Rescaled & 64.6 & 69.8 & 70.8 & 74.1 & 82.2 & 83.1 & 54.5 & 55.4 & 55.1 & 62.8 & 79.5 & 78.9 \\
Flux Fill $\to$ FLUX.1-dev & 66.9 & 74.0 & 75.6 & 70.2 & 77.6 & 79.7 & 52.3 & 52.3 & 51.4 & 59.4 & 61.7 & 62.5 \\
Flux Fill $\to$ SD 3.5 Large & 62.6 & 68.3 & 69.8 & 74.1 & 82.1 & 83.3 & 53.1 & 54.5 & 54.1 & 56.3 & 58.7 & 58.8 \\
\midrule
SDXL-Inp. $\to$ Real Rescaled & 69.6 & 78.1 & 78.1 & 85.7 & 93.1 & 93.4 & 59.1 & 63.9 & 64.0 & 85.8 & 94.9 & 95.1 \\
SDXL-Inp. $\to$ FLUX.1-dev & 60.2 & 66.6 & 67.3 & 75.2 & 83.8 & 84.6 & 55.0 & 57.1 & 55.9 & 64.8 & 71.0 & 71.4 \\
SDXL-Inp. $\to$ SD 3.5 Large & 64.9 & 71.4 & 72.1 & 79.6 & 87.8 & 88.8 & 58.1 & 60.8 & 60.2 & 62.6 & 69.2 & 70.7 \\
\bottomrule
\end{tabular}
}
\caption{Background-matched inpainting detection (Acc at 0.5 threshold, AUC, AP; \%) (inpainted vs.\ base image). Each trained model discriminates inpainted images from their exact base images, so the only distinguishing signal is the editing step itself; balanced paired test split.}
\label{tab:iterative_forgery}
\end{table*}

\subsubsection{Inpainting Detection}

We evaluate detection of local manipulations (semantic inpainting) against real images. As in the full-image setup, ResNet50, CLIP, LOTA, and UFD are fine-tuned on each inpainting variant versus real images, while the remaining detectors are evaluated out-of-the-box.

The baseline inpainting detection results (Table~\ref{tab:inpainting_baselines} in Appendix~\ref{sec:edit_vs_real}) show that detecting local manipulations on real backgrounds is challenging across the board. Models evaluated in a zero-shot manner, like DistilDIRE, FreqNet, and NPR, remain near random-guess levels across all backgrounds. AeroBlade and AIDE achieve moderate accuracy when inpainting is applied to synthetic backgrounds (AeroBlade: 75.7\% for FLUX.1-dev and 65.2\% for SD 3.5 Large; AIDE: 69.0\% and 60.3\%) but both fail completely on real rescaled images (49.1\% and 49.2\%). Stacking inpainting on top of an already generated image slightly \textit{reduces} its detectability: comparing with Table~\ref{tab:full_image_baselines}, CommFor drops from 73.1\% to 69.8\% on FLUX.1-dev and from 69.4\% to 66.4\% on SD~3.5~Large, with AeroBlade showing a similar 1.7--3.3~pp decline. A paired Wilcoxon signed-rank test on per-image scores confirms that both declines are statistically significant ($p<10^{-7}$ for both detectors on both generator backgrounds; details in Table~\ref{tab:wilcoxon_decline} in Appendix~\ref{sec:significance_testing}). The effect is nevertheless small and detectability remains anchored to that of the underlying generator. Indeed, an edit-vs-real score mostly reflects the base: zero-shot AIDE gives AUC 97 on unedited FLUX.1-dev images and 96 on their edited versions. SDXL-Inpainting edits are easier for zero-shot detectors than FLUX.1-Fill edits (e.g., CommFor AUC 85.7 vs.\ 51.3 on real backgrounds), consistent with their larger changes outside the mask, while trained detectors score both editors similarly.

The seemingly strong results of the trained detectors on the \textit{Real Rescaled} background (up to 93.2\% for LOTA) must, however, be interpreted with care. Because the real class consists of the original photographs, the two classes differ not only in the inpainted region but also in preprocessing. The background-matched control in Table~\ref{tab:iterative_forgery}, which discriminates the same inpainted images from identically rescaled but untouched photographs, quantifies this cue; retrained on the matched pair, LOTA drops from 93.2\% to 54.5\% (AUC 55.4), and the model trained against original photographs labels 86\% of benign rescaled images as fake --- its score reflects resampling detection rather than manipulation detection. The same holds for CLIP under matched compression: its edit-vs-real detector reaches AUC 84 on rescaled but unedited photographs, against 92 with the edit. CLIP retains a genuine but far more modest inpainting signal (91.6\% $\to$ 74.1\%), with ResNet50 at 64.6\% and UFD at 62.8\%. The end-to-end numbers remain practically relevant --- a manipulated image does carry its processing traces --- but they should not be read as evidence of localized-manipulation detection; indeed, detectors trained this way flag most ordinary upscaled photographs as fake.

\subsubsection{Recursive Generative Inpainting Detection}

To probe how detectors cope with layered manipulation, we evaluate \textit{recursive generative inpainting detection}: the task of identifying a locally inpainted region when the surrounding background is itself synthetic. This setting removes the most easily exploitable cue --- the distributional mismatch between a real background and a synthetic foreground --- testing whether a detector can recognize manipulation traces without any inter-region contrast. Each model is trained and evaluated to discriminate fully generated images from their recursively inpainted counterparts, produced by applying FLUX.1-Fill to backgrounds generated by FLUX.1-dev and SD~3.5~Large. Results are reported in Table~\ref{tab:iterative_forgery}, which also includes the background-matched real control introduced above, so across its three rows the base image varies from real to fully synthetic under a constant protocol.

Without the real-vs-synthetic background cue, detection accuracy drops for all methods. Separating FLUX.1-dev images from their FLUX.1-Fill edits drives the accuracy of LOTA to 52.3\%, trained UFD to 59.4\%, and even the otherwise saturated CLIP to 70.2\%. The drop happens across all three backgrounds: when the classes differ only in the inpainting, accuracy stays within 52.3--74.1\% whether the shared background is real or synthetic. Detectors thus respond to global distributional mismatches (preprocessing traces or synthesis signatures) and only weakly to the edit itself, in line with concurrent evidence that detector decisions are driven by global, VAE-induced artifacts rather than by the manipulated content~\cite{nebioglu2026overrely}.

The second editor confirms this picture. SDXL-Inpainting edits are easier to separate from their base (CLIP AUC 93/84/88 on real/FLUX.1-dev/SD~3.5 backgrounds, vs.\ 82/78/82 for FLUX.1-Fill), yet for both editors detection is harder on synthetic than on real backgrounds, and hardest on FLUX.1-dev. Zero-shot detectors remain weak against the exact base (mean AUC of CommFor, AIDE, and AeroBlade: 51/46/49 for FLUX.1-Fill and 71/51/61 for SDXL-Inpainting edits). Part of the trained detectors' signal lies outside the mask: after pasting the original pixels back outside the mask and retraining, CLIP AUC on FLUX.1-Fill edits drops from 82/78/82 to 75/76/75 and ResNet50 to 69/72/68, so a weaker but genuine edit signal remains. Detectability also grows with edit size: CLIP AUC is 66--76 for the smallest third of masks and 87--91 for the largest.

Edit-vs-base detectors transfer poorly between editors. A CLIP head trained on FLUX.1-Fill edits reaches AUC 74/60/71 on SDXL-Inpainting edits, and one trained on SDXL-Inpainting edits 68/63/69 on FLUX.1-Fill edits; LOTA is near chance in both directions (48--55). Edit-vs-real detectors, in contrast, transfer between editors without loss (LOTA AUC 98--99), which again shows that edit-vs-real scores mostly measure the base.

Localization architectures show the same weakness (Table~\ref{tab:trufor} in Appendix~\ref{sec:localization}). Zero-shot, TruFor reaches only 36 mIoU (detection AUC 49--50) and FakeShield fails (1 mIoU). On DSO-1~\cite{carvalho2013dso1}, a benchmark used in the original publications, TruFor reproduces its published results almost exactly (detection AUC 98.7 vs.\ 98.4; localization F1 97.5 vs.\ 97.3) and FakeShield, with the same 4-bit configuration, reaches 37--47 mIoU vs.\ its reported 48, so the collapse on FakeFlickr is a genuine generalization failure, not an evaluation artifact. Fine-tuning on FakeFlickr restores TruFor on real and SD~3.5~Large backgrounds (mIoU above 90), but on FLUX.1-dev backgrounds it saturates at 78 mIoU: as in classification, detection is harder when the inpainted region and its surroundings share the same generative fingerprint. TruFor fine-tuned on SDXL-Inpainting edits reaches AUC 100/90/97. Transfer between the two editors, however, works only on real backgrounds (AUC 97--100 in both directions); it fails on FLUX.1-dev (37 and 56) and is partial on SD~3.5 Large (85 and 67). Fine-tuning on edits of a known editor is thus a simple first baseline for recursive inpainting, while transfer to unseen editors on synthetic backgrounds remains an open problem. Both the zero-shot TruFor-vs-FakeShield gap and TruFor's fine-tuning gain are significant under a paired Wilcoxon signed-rank test (Table~\ref{tab:wilcoxon_localization} in Appendix~\ref{sec:significance_testing}).

\section*{Conclusions}

We introduce FakeFlickr, a paired benchmark of 350K fully generated or locally edited images with aligned real counterparts for controlled, artifact-level evaluation, covering recursive generative inpainting with two editors and distilled few-step generators --- previously two underexplored settings. Our experiments show that while full-image detection is nearly saturated, cross-generator transfer is limited mainly by threshold calibration, and once resolution is controlled the architecture-family effect largely disappears; current detectors detect local inpainting mostly when the two classes differ in ancillary global cues (preprocessing traces or a real-vs-synthetic background mismatch) and only weakly through localized manipulation evidence. Fine-tuned localization models detect the edits of a known editor, but transfer between editors only on real backgrounds. We further show that the paired design prevents the content shortcuts that unpaired data rewards. We hope FakeFlickr fosters detectors that generalize across generators and localize AI-generated manipulations.

\subsubsection{Limitations}
FakeFlickr inherits the semantic distribution of Flickr30k, excluding specialized domains (e.g., documents, satellite imagery). Most results come from single training runs. Finally, the benchmark covers contemporary open-weight diffusion and flow-matching generators, but excludes GANs, autoregressive models, and proprietary systems.

\section*{Acknowledgments}
Code and the full benchmark are publicly available. Code is released under the MIT license, masks and annotations under CC~BY~4.0, and generated images under CC~BY-NC~4.0; the real photographs remain subject to the Flickr30k terms of use.

We gratefully acknowledge Polish high-performance computing infrastructure PLGrid (HPC Center: ACK Cyfronet AGH) for providing computer facilities and support within computational grant no. PLG/2025/018849.

\FloatBarrier
\appendix
\section{Generation Hyperparameters}
\label{sec:generation_hyperparameters}

Table~\ref{tab:generation_hyperparams} lists the sampler hyperparameters used for every generative model in FakeFlickr. As described in the main text, each image is generated at an aspect-ratio-matched bucket resolution derived from the source photograph, with model-specific bucket grids. FLUX.1-dev and Z-Image Turbo use a native-resolution grid whose area grows with the aspect ratio ($1024{\times}1024$ up to $2048{\times}1152$\,px, i.e.\ 1.0--2.4\,MP); SD 3.5 Large uses an approximately one-megapixel grid ($1024{\times}1024$ to $1536{\times}640$\,px); SD 1.5 and SDXL Turbo use a correspondingly scaled quarter-megapixel grid at the 512\,px base ($512{\times}512$ to $768{\times}320$\,px); FLUX.1-Fill and SDXL-Inpainting (strength 0.99) inherit the resolution of the background image they inpaint. The per-image seed, prompt, and sampler settings actually used for every generated image are recorded in the released generation logs (JSONL, one record per image; released along with the dataset). Caption rewriting in the inpainting pipeline uses Gemma 3 12B (served via Ollama) with sampling temperature 2.5.

\section{Dataset Quality and Generation Metrics}
\label{sec:quality}

FakeFlickr is meant to test detectors on high-quality synthetic content. If the generated images were blurry, off-topic, or visibly degraded, a detector could separate them from real photographs on quality alone, without learning any generation artifacts. We therefore characterize every subset with complementary quality and alignment metrics (Table~\ref{tab:quality_metrics}); the main text (Section ``Dataset Quality and Generation Metrics'') gives a short summary of these results.

\textbf{Metrics.}
\begin{itemize}
\item \textbf{CLIP score}~\cite{hesselCLIPScoreReferencefreeEvaluation2022} measures text--image alignment as the cosine similarity ($\times 100$) between the CLIP ViT-B/32 embeddings of the image and of a caption, averaged over the five Flickr30k captions of the scene.
\item \textbf{MUSIQ}~\cite{ke2021musiq} is a no-reference image quality predictor (a multi-scale Transformer trained on human quality ratings), applied at native resolution.
\item \textbf{HPSv2}~\cite{wu2023human} predicts human preference for an image given its caption.
\item \textbf{FID} (Fr\'{e}chet Inception Distance) compares the distribution of Inception-v3 features (2048-dimensional pool features of images resized to $299\times299$) of each fully generated subset with that of the real Flickr30k photographs.
\item \textbf{SSIM} and \textbf{LPIPS} (AlexNet) are full-reference metrics computed only for the inpainting variants, between each full inpainted image and the exact base image it was edited from. They measure how much the edit changes the image as a whole: the replaced region together with the slight changes that both editors also introduce outside the mask.
\end{itemize}
\begin{table}[!htb]
\centering
\setlength{\tabcolsep}{3pt}
{\small
\begin{tabular}{l c c c}
\toprule
Model & Steps & \makecell{Guidance\\scale} & \makecell{Base\\resolution} \\
\midrule
FLUX.1-dev & 25 & 2.5 & 1024 \\
SD 1.5 & 50 & 7.5 & 512 \\
SD 3.5 Large & 28 & 4.5 & 1024 \\
SDXL Turbo & 2 & 0.0 & 512 \\
Z-Image Turbo & 9 & 0.0 & 1024 \\
FLUX.1-Fill-dev & 25 & 30.0 & \makecell{inherits\\background} \\
SDXL-Inpainting & 25 & 8.0 & \makecell{inherits\\background} \\
\bottomrule
\end{tabular}
}
\caption{Sampler hyperparameters by generative model.}
\label{tab:generation_hyperparams}
\end{table}

CLIP score, MUSIQ, and HPSv2 are averaged over the 1{,}000 images of the Flickr30k Entities test split, and SSIM and LPIPS over the same 1{,}000 test images of each inpainting variant. Avg Rank is the mean rank of a T2I generator across CLIP score, MUSIQ, HPSv2, and FID (1 = best).

\begin{table*}[!t]
\centering
\setlength{\tabcolsep}{2pt}
{\small
\begin{tabular}{l c c c c c c c}
\toprule
Model & CLIP $\uparrow$ & MUSIQ $\uparrow$ & HPSv2 $\uparrow$ & FID $\downarrow$ & Avg Rank $\downarrow$ & SSIM $\uparrow$ & LPIPS $\downarrow$ \\
\midrule
Real (Flickr30k) & 31.50 & 70.78 & -- & -- & -- & -- & -- \\
Real Rescaled & 31.48 & 59.28 & -- & -- & -- & -- & -- \\
\midrule
FLUX.1-dev & 30.31 & 65.96 & 0.286 & 19.42 & 3.3 & -- & -- \\
Stable Diffusion 1.5 & 29.67 & 68.81 & 0.271 & 17.41 & 4.0 & -- & -- \\
Stable Diffusion 3.5 Large & \textbf{31.34} & 71.99 & \textbf{0.288} & \textbf{16.92} & \textbf{1.3} & -- & -- \\
SDXL Turbo & 30.11 & \textbf{72.85} & 0.279 & 22.00 & 3.3 & -- & -- \\
Z-Image Turbo & 30.58 & 70.71 & 0.285 & 22.09 & 3.3 & -- & -- \\
\midrule
Flux Fill $\to$ Real Rescaled & 29.77 & 58.69 & -- & -- & -- & 0.812 & \textbf{0.152} \\
Flux Fill $\to$ FLUX.1-dev & 29.02 & 64.91 & -- & -- & -- & \textbf{0.845} & 0.167 \\
Flux Fill $\to$ SD 3.5 Large & 30.05 & 71.52 & -- & -- & -- & 0.787 & 0.173 \\
\midrule
SDXL-Inp. $\to$ Real Rescaled & 29.26 & 60.96 & -- & -- & -- & 0.707 & 0.202 \\
SDXL-Inp. $\to$ FLUX.1-dev & 28.92 & 66.07 & -- & -- & -- & 0.794 & 0.179 \\
SDXL-Inp. $\to$ SD 3.5 Large & 30.14 & 70.97 & -- & -- & -- & 0.721 & 0.182 \\
\bottomrule
\end{tabular}
}
\caption{Quality and alignment metrics across different generators in the FakeFlickr dataset. Arrows indicate whether higher ($\uparrow$) or lower ($\downarrow$) values are better. The best scores are bolded. SSIM and LPIPS compare each full inpainted image with its exact base image (1,000 test images per variant).}
\label{tab:quality_metrics}
\end{table*}

\textbf{Fully generated images.} All five generators reach CLIP scores close to that of the real photographs (29.67--31.34 vs.\ 31.50), so the generated images depict the captioned scenes. Stable Diffusion 3.5 Large achieves the best text--image alignment (31.34), the highest HPSv2 (0.288), and the lowest FID (16.92), and hence the best average rank (1.3). In terms of MUSIQ, both SD 3.5 Large (71.99) and the distilled SDXL Turbo (72.85) exceed the real images (70.78), although SDXL Turbo lags in text alignment and FID. A MUSIQ score above that of real photographs does not imply higher realism: MUSIQ rewards sharp, clean, well-exposed images, whereas many Flickr30k photographs are amateur snapshots with noise and blur. The two distilled models have the highest FID (22.00 and 22.09): their images are visually appealing but statistically furthest from the real photographs. FLUX.1-dev shows lower aesthetic scores in our pipeline, which may stem from the zero-shot application of complex multi-sentence Flickr30k prompts without specialized prompt engineering. Overall, no generator produces visibly degraded images, so detection on FakeFlickr cannot rely on poor image quality.

\textbf{Real Rescaled.} The \textit{Real Rescaled} subset contains the original photographs upsampled with Lanczos interpolation to the working resolution of the inpainting models; these images are the real backgrounds of the inpainting track. Upsampling leaves the content, and thus the CLIP score, unchanged (31.48 vs.\ 31.50) but lowers MUSIQ from 70.78 to 59.28, because interpolation softens fine detail. This preprocessing difference is itself a detection cue (Section~\ref{sec:inpainting_results}).

\textbf{Inpainting variants.} Inpainting replaces only one entity-grounded region (the median mask covers 15--17\% of the image), so the overall quality of an edited image stays anchored to that of its background. FLUX.1-Fill lowers MUSIQ only marginally (59.28 $\to$ 58.69 on Real Rescaled, 65.96 $\to$ 64.91 on FLUX.1-dev, 71.99 $\to$ 71.52 on SD 3.5 Large), and SDXL-Inpainting changes it in both directions (59.28 $\to$ 60.96, 65.96 $\to$ 66.07, and 71.99 $\to$ 70.97). The CLIP score decreases by about one to two points for both editors (28.92--30.14), as expected: the edited entity is replaced according to a rewritten phrase (e.g., ``cards'' $\to$ ``dice''), so the edited image no longer fully matches the original captions. FLUX.1-Fill preserves its base closely (SSIM 0.787--0.845, LPIPS 0.152--0.173), with the highest structural similarity on FLUX.1-dev backgrounds (0.845) and the best perceptual similarity on real rescaled images (0.152). SDXL-Inpainting preserves its base less faithfully (SSIM 0.707--0.794, LPIPS 0.179--0.202), in line with its larger changes outside the mask; this also makes its edits easier to detect (Section~\ref{sec:inpainting_results}).

\section{Frequency Analysis}
\label{sec:frequency_analysis}
\begin{figure}[t]
    \centering
    \includegraphics[width=\columnwidth]{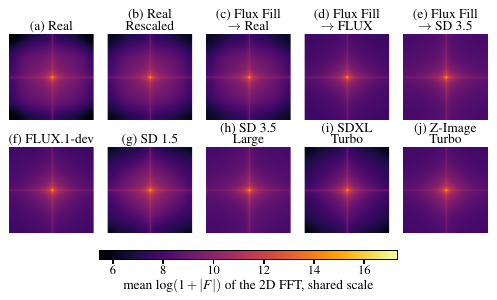}

    \caption{Averaged 2D Fourier magnitude spectra (log scale) for each FakeFlickr subset. All panels share one normalization; the color bar gives the log-magnitude scale. The top row shows real, rescaled, and inpainted variants; the bottom row shows fully generated images from five T2I models. Differences in high-frequency energy and spectral symmetry reveal model-specific artifacts.}
    \label{fig:frequency_analysis}
\end{figure}

To characterize the low-level statistical fingerprints left by each generator, we compute the average 2D Fourier magnitude spectrum over 1,000 paired test images per subset. Each image is converted to grayscale, resized to $512\times512$ pixels using Lanczos interpolation, and transformed via a 2D FFT. The resulting log-scaled magnitude spectra are averaged element-wise and visualized in Fig.~\ref{fig:frequency_analysis}.

Real images exhibit an orientation-isotropic spectrum with substantial energy up to the highest frequencies, including the corners corresponding to diagonal detail --- a signature of camera sensor noise distributed uniformly across orientations. Real Rescaled images largely preserve this structure but show a subtle roll-off at the highest frequencies due to the upsampling interpolation.

A striking difference separates the older U-Net--based generators from the newer Transformer-based ones. SD~1.5, which relies on a convolutional U-Net architecture, produces a spectrum that most closely resembles the real distribution: energy falls off uniformly from the center, with relatively high content in the diagonal (corner) frequencies. In contrast, FLUX.1-dev and SD~3.5~Large --- both built on Diffusion Transformer (DiT) architectures --- display a pronounced cross-shaped artifact with strong energy concentrated along the horizontal and vertical axes, while the corners of the spectrum are conspicuously dark.

The distilled models (SDXL Turbo, Z-Image Turbo) exhibit intermediate spectral signatures despite coming from different architecture families (U-Net-based vs.\ DiT-based): aggressive distillation and few denoising steps introduce their own high-frequency suppression patterns. For the inpainting variants, the spectra are dominated by their background source, indicating that the localized manipulation contributes negligibly to the global frequency response.

\section{Detection Models}
\label{sec:detectors}
The following selection of diverse detectors spanning different generations of synthetic-image forensics has been considered.

\begin{itemize} 
\item \textbf{ResNet50}: A widely used CNN baseline, initialized with ImageNet-1K weights and equipped with a trainable classification head for binary classification (real vs.~synthetic), providing a supervised discriminative baseline without vision--language pretraining.
\item \textbf{CLIP ViT-B/32} (frozen, MLP head): A detector utilizing frozen features from the CLIP vision encoder with a trainable two-layer MLP classification head, assessing the effectiveness of large-scale vision--language representations for synthetic-image detection.
\item \textbf{LOTA (Bit-Planes Guided AI-Generated Image Detection)}~\cite{Wang_2025_ICCV}: A recent SOTA detector that extracts a noise representation from the least significant bit-planes of an image, selects informative regions with a maximum-gradient patch selection heuristic, and classifies them with a lightweight noise-based classifier, achieving strong cross-generator generalization at millisecond-level inference cost.
\item \textbf{Universal Fake Detect (UFD)~\cite{ojha2023fakedetect}}: A CLIP-based universal detector that trains a linear classifier on frozen CLIP ViT-L/14 features of real and ProGAN-generated images and is designed to generalize to unseen generative models, evaluated in both supervised and zero-shot settings to assess generalization to unseen generators.
\item \textbf{Community Forensics (CommFor)~\cite{Park_2025_CVPR}}: A recent SOTA detector trained on images produced by thousands of generative models collected from online communities, evaluated in a zero-shot setting to measure robustness under broad generator diversity.
\item \textbf{AeroBlade~\cite{ricker2024aeroblade}}: A training-free forensic method that identifies images generated by latent diffusion models by exploiting the reconstruction error of their underlying autoencoders.
\item \textbf{DistilDIRE~\cite{lim2024distildire}}: A lightweight deepfake detection framework that uses knowledge distillation to accelerate the original DIRE method~\cite{wang2023dire}, functioning as an efficient, one-step inversion zero-shot detector.
\item \textbf{AIDE~\cite{yan2024aide}}: A hybrid-feature detector (AI-generated Image DEtector with Hybrid Features) that combines multiple experts --- DCT-based patch experts capturing high- and low-frequency artifacts and an SRM noise branch --- with a semantic ConvNeXt/CLIP backbone, representing methods that fuse low-level artifact cues with high-level semantic features for generalizable detection.
\item \textbf{FreqNet~\cite{tan2024frequencyaware}}: A frequency-aware deepfake detection architecture that extracts source-agnostic high-frequency features to improve generalization across different generative models.
\item \textbf{NPR~\cite{tan2023rethinking}}: A detection method based on Neighboring Pixel Relationships, designed to identify structural artifacts introduced by upsampling operators in generative models.
\item \textbf{TruFor~\cite{guillaro2023trufor}}: A forensic foundation model originally developed for image manipulation detection and localization. Although not specifically designed for AI-generated imagery, its ability to identify localized inconsistencies and authenticity cues makes it a relevant baseline for assessing robustness to synthetic content and recursive generative editing. 
\item \textbf{FakeShield~\cite{xuFakeShieldExplainableImage2025}}: An explainable image forgery detection and localization method based on multi-modal large language models, providing a contemporary benchmark for semantic-level forensic localization.
\end{itemize}

\section{Training Details}
\label{sec:training}

In this section, we provide the implementation and training details for the baseline models evaluated in our benchmark. The experiments were implemented using the PyTorch framework (torch 2.5.1, CUDA 12.1). Training and evaluation ran on a heterogeneous set of resources: an NVIDIA GH200 cluster (CUDA 12.8) and an NVIDIA V100 cluster, as well as a local workstation (NVIDIA RTX 3090) for smaller-scale runs and evaluation. Unless otherwise noted, every reported cell in the main tables corresponds to a single training/evaluation run. The ResNet50 and CLIP pipelines fix the random seed (180) across the Python, NumPy, and PyTorch/CUDA generators, and LOTA uses its repository's default seed (42); UFD fine-tuning and TruFor training use the original training scripts, which do not expose seed control, so we release all trained checkpoints, making every reported evaluation exactly reproducible. Per-image generation seeds are recorded in the released generation logs. The only exception to the single-run protocol is the mirror/distinct paired-design validation, which is averaged over five random seeds (Section~\ref{sec:paired_design}), and a ResNet50 seed study (seeds 180, 1, 2) on Table~3: on the diagonal, accuracy is $93.8\pm0.1$\% and AUC $98.6\pm0.1$; off the diagonal, accuracy is $70.0\pm0.6$\% and AUC $83.1\pm0.5$ (mean $\pm$ standard deviation over seeds). Detector training hyperparameters follow the defaults of the corresponding original repositories and papers, and generation settings follow each model's official recommendations; no per-dataset hyperparameter search was performed.

\textbf{ResNet50.} We utilize the ResNet50 architecture initialized with ImageNet-1K pre-trained weights. To adapt the model for binary classification (real vs. AI-generated), we freeze the backbone parameters and replace the final fully connected layer with a custom classification head. The new head consists of a linear layer (from 2048 to 256 dimensions), followed by a ReLU activation, a dropout layer with a probability of 0.4, and a final linear layer mapping to a single output with a Sigmoid activation. The model is trained for 20 epochs using the Adam optimizer \cite{kingma2015adam} with a learning rate of $0.001$, reduced via a \texttt{ReduceLROnPlateau} scheduler (mode max on validation accuracy, patience 3, factor 0.5). We optimize the Binary Cross Entropy (BCE) loss and use a batch size of 32. Only 
parameters of the classification head are updated during training. For data augmentation, we first resize the smallest image dimension to 256, apply a random crop of $224 \times 224$ pixels, random JPEG compression (quality range 70--95 with $p=0.1$), random horizontal flipping ($p=0.5$), random brightness and contrast adjustments ($p=0.2$), and Gaussian noise addition ($p=0.2$). Both training and testing images are normalized using the standard ImageNet mean and standard deviation. Following the dataset construction procedure described in the main paper (``Fully generated images pipeline''), we use the official Flickr30k Entities validation and test splits (1{,}000 image identifiers each, yielding 2{,}000 paired real/fake images per split), with the remaining 29{,}783 identifiers forming the training set. Splits are defined over source image identifiers, so no Flickr photograph appears in more than one split.

\textbf{CLIP (frozen, MLP head).} Similarly to the ResNet50 setup, we employ the frozen vision encoder from CLIP as the feature extractor. We append 
the identical custom classification head (linear projection to 256, ReLU, Dropout of 0.4, and a final linear layer with Sigmoid) to the pooled output of the encoder. The model is trained using the same loss, optimizer, and hyperparameter settings as ResNet50. Data augmentation mirrors the ResNet50 pipeline, with the exception of using CLIP-specific normalization values for the mean and standard deviation.

\textbf{Universal Fake Detect (UFD).} We utilize the original architecture from the UFD paper, which consists of a frozen CLIP:ViT-L/14 backbone and a linear classification head. Rather than training from scratch, we initialize the classification head with the original pre-trained weights provided by the authors and fine-tune it on our dataset. To prevent class imbalance during training and validation, the subsets of real and synthetic images are strictly equalized (1:1 ratio). The model is fine-tuned for 5 epochs using the AdamW optimizer \cite{loshchilov2019decoupled} with a learning rate of $0.0001$ and a batch size of 32.

\textbf{LOTA.} The model is trained for 10 epochs using a batch size of 64 and the Adam optimizer \cite{kingma2015adam} with an initial learning rate of $0.0001$. The learning rate is dynamically adjusted using a polynomial decay schedule. The loss function employed is Binary Cross Entropy (BCE). 

\textbf{TruFor.} We configure TruFor with the \texttt{detconfcmx} architecture, utilizing the Mit-B2 backbone and an MLPDecoder. The model operates on dual modalities (RGB and NP++), with the NoisePrint++ (NP++) module frozen during training. It is trained for 25 epochs using the Stochastic Gradient Descent (SGD) optimizer with a learning rate of $0.005$, momentum of $0.9$, and weight decay of $0.0005$. The batch size is set to 8 per GPU, and the input images are processed at a resolution of $512 \times 512$ pixels. The objective function minimizes a combined Dice and cross-entropy localization loss. Data augmentation includes random scaling (scale limit between $-0.5$ and 0.5, $p=0.5$) and random JPEG compression (quality 30--100, $p=0.5$).

\textbf{Zero-shot detectors.} All remaining detectors are evaluated with the authors' publicly released checkpoints, without any training on FakeFlickr. 

UFD (zero-shot) uses the original linear head on the frozen CLIP ViT-L/14 backbone. CommFor uses the official \texttt{commfor-model-224} ViT-S checkpoint. AIDE uses the authors' Stable Diffusion 1.4-trained checkpoint. FreqNet and NPR use their ProGAN-trained checkpoints. DistilDIRE combines the ImageNet-trained student with the unconditional $256 \times 256$ ADM diffusion model for one-step noise extraction. FakeShield uses the public \texttt{fakeshield-v1-22b} weights with both modules loaded under 4-bit quantization; a control run on DSO-1 confirmed that this quantization does not degrade its localization performance. AeroBlade, being training-free, computes reconstruction distances through the autoencoders of Stable Diffusion 1.5, Stable Diffusion 2 (base), and Kandinsky 2.1, taking the minimum reconstruction distance across autoencoders, computed at the second LPIPS (VGG) layer, following the best configuration of the original paper. TruFor (zero-shot) uses the officially released weights. 

All zero-shot detectors operate on format-equalized (JPEG~q90) images at a fixed 0.5 decision threshold, except AeroBlade, whose global threshold is calibrated once on the held-out validation split.

\section{Cross-Generator AUC and AP Matrices}
\label{sec:cross_auc_ap}

\subsection{Full AUC and AP Matrices}

\begin{table*}[!t]
\centering
\setlength{\tabcolsep}{3pt}
{\small
\begin{minipage}[t]{0.49\textwidth}\centering {\small ResNet50}\\[2pt]
\begin{tabular}{l ccccc}
\toprule
Train $\backslash$ Test & FLUX & SD 1.5 & SD 3.5 & SDXL-T & Z-Img \\
\midrule
FLUX & \textbf{98.2} & 73.4 & 88.2 & 88.9 & 91.3 \\
SD 1.5 & 68.6 & \textbf{98.7} & 82.0 & 86.6 & 77.2 \\
SD 3.5 & 87.8 & 82.2 & \textbf{98.1} & 77.0 & 89.9 \\
SDXL-T & 84.1 & 77.8 & 72.0 & \textbf{99.5} & 82.9 \\
Z-Img & 90.4 & 80.4 & 90.0 & 85.2 & \textbf{98.1} \\
\bottomrule
\end{tabular}
\end{minipage}
\hfill
\begin{minipage}[t]{0.49\textwidth}\centering {\small CLIP ViT-B/32}\\[2pt]
\begin{tabular}{l ccccc}
\toprule
Train $\backslash$ Test & FLUX & SD 1.5 & SD 3.5 & SDXL-T & Z-Img \\
\midrule
FLUX & \textbf{99.9} & 87.4 & 99.8 & 98.4 & 99.9 \\
SD 1.5 & 88.3 & \textbf{100.0} & 94.8 & 99.7 & 90.8 \\
SD 3.5 & 98.9 & 92.1 & \textbf{100.0} & 98.6 & 99.8 \\
SDXL-T & 95.5 & 96.9 & 97.4 & \textbf{100.0} & 96.9 \\
Z-Img & 99.0 & 89.4 & 99.8 & 98.3 & \textbf{100.0} \\
\bottomrule
\end{tabular}
\end{minipage}
\\[6pt]
\begin{minipage}[t]{0.49\textwidth}\centering {\small LOTA}\\[2pt]
\begin{tabular}{l ccccc}
\toprule
Train $\backslash$ Test & FLUX & SD 1.5 & SD 3.5 & SDXL-T & Z-Img \\
\midrule
FLUX & \textbf{99.0} & 95.2 & 96.0 & 96.6 & 98.9 \\
SD 1.5 & 99.2 & \textbf{98.3} & 97.4 & 97.2 & 99.1 \\
SD 3.5 & 99.0 & 96.5 & \textbf{97.7} & 97.1 & 98.8 \\
SDXL-T & 98.1 & 92.0 & 94.4 & \textbf{97.0} & 98.3 \\
Z-Img & 98.9 & 94.3 & 95.9 & 96.7 & \textbf{99.1} \\
\bottomrule
\end{tabular}
\end{minipage}
\hfill
\begin{minipage}[t]{0.49\textwidth}\centering {\small UFD (trained)}\\[2pt]
\begin{tabular}{l ccccc}
\toprule
Train $\backslash$ Test & FLUX & SD 1.5 & SD 3.5 & SDXL-T & Z-Img \\
\midrule
FLUX & \textbf{96.1} & 94.1 & 96.1 & 99.3 & 97.7 \\
SD 1.5 & 96.0 & \textbf{99.7} & 96.5 & 99.3 & 96.6 \\
SD 3.5 & 95.0 & 93.9 & \textbf{97.0} & 98.7 & 95.6 \\
SDXL-T & 96.3 & 98.5 & 97.3 & \textbf{99.9} & 97.9 \\
Z-Img & 95.9 & 93.2 & 95.6 & 98.8 & \textbf{97.8} \\
\bottomrule
\end{tabular}
\end{minipage}
\\[6pt]
}
\caption{Cross-generator ROC-AUC (\%) for the detectors of Table~\ref{tab:cross_resnet} (paper protocol). Rows: training source; columns: test source; diagonal: in-distribution (\textbf{bolded}).}
\label{tab:cross_auc}
\end{table*}

\begin{table*}[!t]
\centering
\setlength{\tabcolsep}{3pt}
{\small
\begin{minipage}[t]{0.49\textwidth}\centering {\small ResNet50}\\[2pt]
\begin{tabular}{l ccccc}
\toprule
Train $\backslash$ Test & FLUX & SD 1.5 & SD 3.5 & SDXL-T & Z-Img \\
\midrule
FLUX & \textbf{98.2} & 71.8 & 88.2 & 89.5 & 91.6 \\
SD 1.5 & 66.2 & \textbf{98.7} & 80.3 & 86.6 & 74.9 \\
SD 3.5 & 88.1 & 82.4 & \textbf{98.1} & 78.5 & 89.9 \\
SDXL-T & 84.3 & 77.8 & 71.5 & \textbf{99.5} & 83.8 \\
Z-Img & 90.2 & 78.1 & 89.6 & 86.2 & \textbf{98.1} \\
\bottomrule
\end{tabular}
\end{minipage}
\hfill
\begin{minipage}[t]{0.49\textwidth}\centering {\small CLIP ViT-B/32}\\[2pt]
\begin{tabular}{l ccccc}
\toprule
Train $\backslash$ Test & FLUX & SD 1.5 & SD 3.5 & SDXL-T & Z-Img \\
\midrule
FLUX & \textbf{99.9} & 87.3 & 99.8 & 98.5 & 99.9 \\
SD 1.5 & 87.1 & \textbf{100.0} & 94.2 & 99.7 & 90.0 \\
SD 3.5 & 99.1 & 91.8 & \textbf{100.0} & 98.5 & 99.9 \\
SDXL-T & 95.8 & 97.0 & 97.4 & \textbf{100.0} & 97.0 \\
Z-Img & 99.1 & 88.7 & 99.8 & 98.3 & \textbf{100.0} \\
\bottomrule
\end{tabular}
\end{minipage}
\\[6pt]
\begin{minipage}[t]{0.49\textwidth}\centering {\small LOTA}\\[2pt]
\begin{tabular}{l ccccc}
\toprule
Train $\backslash$ Test & FLUX & SD 1.5 & SD 3.5 & SDXL-T & Z-Img \\
\midrule
FLUX & \textbf{99.1} & 94.9 & 95.5 & 96.7 & 99.0 \\
SD 1.5 & 99.3 & \textbf{98.3} & 97.5 & 97.3 & 99.2 \\
SD 3.5 & 99.2 & 96.7 & \textbf{97.9} & 97.4 & 99.1 \\
SDXL-T & 98.4 & 90.8 & 93.7 & \textbf{97.2} & 98.5 \\
Z-Img & 99.1 & 93.0 & 95.6 & 96.7 & \textbf{99.1} \\
\bottomrule
\end{tabular}
\end{minipage}
\hfill
\begin{minipage}[t]{0.49\textwidth}\centering {\small UFD (trained)}\\[2pt]
\begin{tabular}{l ccccc}
\toprule
Train $\backslash$ Test & FLUX & SD 1.5 & SD 3.5 & SDXL-T & Z-Img \\
\midrule
FLUX & \textbf{95.8} & 94.1 & 95.9 & 99.3 & 97.5 \\
SD 1.5 & 95.8 & \textbf{99.8} & 96.4 & 99.3 & 96.6 \\
SD 3.5 & 94.8 & 94.0 & \textbf{96.8} & 98.8 & 95.5 \\
SDXL-T & 96.1 & 98.5 & 97.2 & \textbf{99.9} & 98.0 \\
Z-Img & 95.7 & 93.4 & 95.5 & 98.8 & \textbf{97.8} \\
\bottomrule
\end{tabular}
\end{minipage}
\\[6pt]
}
\caption{Cross-generator average precision (AP) (\%) for the detectors of Table~\ref{tab:cross_resnet} (paper protocol). Rows: training source; columns: test source; diagonal: in-distribution (\textbf{bolded}).}
\label{tab:cross_ap}
\end{table*}

Table~\ref{tab:cross_resnet} reports cross-generator accuracy matrices together with the off-diagonal means of ROC-AUC and AP. Here, Tables~\ref{tab:cross_auc} and~\ref{tab:cross_ap} give the full AUC and AP matrices, computed from the same per-image scores. Each detector is trained on one generator (rows) and tested on all five (columns); the diagonal is in-distribution. For CLIP, LOTA, and the trained UFD, every off-diagonal AUC is at least 87.4, even in cells where the accuracy in the main text is far lower, so cross-generator transfer is limited mainly by the decision threshold rather than by the ability to rank fakes above real images. ResNet50 transfers worst (off-diagonal AUC 68.6--91.3).

\subsection{Resolution Control}

\begin{table}[!htb]
\centering
\setlength{\tabcolsep}{3pt}
{\small
\begin{tabular}{l l c c}
\toprule
Detector & Protocol & AUC & Gap \\
\midrule
CLIP & paper (resize) & 96.1 & 5.5 \\
 & + matched JPEG & 93.6 & 8.6 \\
 & native crop + matched JPEG & 98.1 & 1.4 \\
\midrule
ResNet50 & paper (resize) & 82.8 & 10.1 \\
 & + matched JPEG & 82.0 & 10.8 \\
 & native crop + matched JPEG & 92.7 & 5.5 \\
\bottomrule
\end{tabular}
}
\caption{Resolution control for cross-generator transfer (retrained detectors), summarizing Table~\ref{tab:cross_rescontrol}. Matched JPEG: each fake is compressed like its paired real photograph; native crop: 224-px crops without resampling. AUC: mean off-diagonal AUC; Gap: mean AUC of within-flow-matching transfer minus mean AUC of cross-family transfer.}
\label{tab:res_control}
\end{table}

\begin{table*}[!t]
\centering
\setlength{\tabcolsep}{3pt}
{\small
\begin{minipage}[t]{0.49\textwidth}\centering {\small CLIP ViT-B/32, accuracy}\\[2pt]
\begin{tabular}{l ccccc}
\toprule
Train $\backslash$ Test & FLUX & SD 1.5 & SD 3.5 & SDXL-T & Z-Img \\
\midrule
FLUX & \textbf{99.2} & 73.6 & 82.0 & 70.8 & 98.2 \\
SD 1.5 & 88.2 & \textbf{99.3} & 80.6 & 75.2 & 95.1 \\
SD 3.5 & 96.0 & 80.0 & \textbf{99.1} & 73.6 & 96.4 \\
SDXL-T & 81.1 & 67.5 & 73.7 & \textbf{99.7} & 94.1 \\
Z-Img & 94.5 & 71.8 & 78.0 & 75.5 & \textbf{99.7} \\
\bottomrule
\end{tabular}
\end{minipage}
\hfill
\begin{minipage}[t]{0.49\textwidth}\centering {\small CLIP ViT-B/32, ROC-AUC}\\[2pt]
\begin{tabular}{l ccccc}
\toprule
Train $\backslash$ Test & FLUX & SD 1.5 & SD 3.5 & SDXL-T & Z-Img \\
\midrule
FLUX & \textbf{100.0} & 97.5 & 99.0 & 97.5 & 100.0 \\
SD 1.5 & 98.7 & \textbf{100.0} & 98.3 & 96.2 & 99.7 \\
SD 3.5 & 99.6 & 97.1 & \textbf{100.0} & 95.8 & 99.7 \\
SDXL-T & 98.6 & 95.3 & 97.4 & \textbf{100.0} & 99.7 \\
Z-Img & 99.7 & 96.9 & 98.2 & 98.1 & \textbf{100.0} \\
\bottomrule
\end{tabular}
\end{minipage}
\\[6pt]
\begin{minipage}[t]{0.49\textwidth}\centering {\small ResNet50, accuracy}\\[2pt]
\begin{tabular}{l ccccc}
\toprule
Train $\backslash$ Test & FLUX & SD 1.5 & SD 3.5 & SDXL-T & Z-Img \\
\midrule
FLUX & \textbf{97.4} & 77.1 & 88.2 & 67.9 & 89.0 \\
SD 1.5 & 84.1 & \textbf{96.5} & 83.2 & 63.8 & 82.0 \\
SD 3.5 & 94.8 & 88.9 & \textbf{95.0} & 71.0 & 93.0 \\
SDXL-T & 79.6 & 60.5 & 67.0 & \textbf{96.9} & 79.5 \\
Z-Img & 89.8 & 65.4 & 82.2 & 67.2 & \textbf{97.3} \\
\bottomrule
\end{tabular}
\end{minipage}
\hfill
\begin{minipage}[t]{0.49\textwidth}\centering {\small ResNet50, ROC-AUC}\\[2pt]
\begin{tabular}{l ccccc}
\toprule
Train $\backslash$ Test & FLUX & SD 1.5 & SD 3.5 & SDXL-T & Z-Img \\
\midrule
FLUX & \textbf{99.7} & 93.4 & 97.2 & 87.8 & 97.1 \\
SD 1.5 & 95.1 & \textbf{99.5} & 95.4 & 84.1 & 95.3 \\
SD 3.5 & 98.9 & 96.0 & \textbf{99.1} & 85.5 & 97.9 \\
SDXL-T & 94.5 & 80.6 & 88.3 & \textbf{99.6} & 94.4 \\
Z-Img & 98.1 & 89.0 & 96.3 & 90.2 & \textbf{99.6} \\
\bottomrule
\end{tabular}
\end{minipage}
\\[6pt]
}
\caption{Cross-generator transfer under the resolution control (summarized in Table~\ref{tab:res_control}): detectors retrained and evaluated on 224-px crops taken at native resolution, with every fake JPEG-compressed like its paired real photograph (\%).}
\label{tab:cross_rescontrol}
\end{table*}

In the main text, transfer is higher among the flow-matching models (FLUX.1-dev, SD~3.5~Large, Z-Image Turbo) than between them and the U-Net models (SD~1.5, SDXL~Turbo). Architecture, however, co-varies with native resolution in our setup (long side 1024--2048\,px vs.\ 512--768\,px). Under the paper protocol every image is resized (shorter side 256\,px) before cropping, so the high-resolution flow-matching images are downsampled much more strongly than the low-resolution U-Net images, and the resulting resampling traces alone could produce the same clustering. Tables~\ref{tab:res_control} and~\ref{tab:cross_rescontrol} test this explanation. The main paper attributes the flow-matching vs.\ U-Net clustering of cross-generator transfer to native resolution rather than architecture, based on a resolution control: detectors are retrained and evaluated on 224-px crops taken at native resolution, and every fake is JPEG-compressed like its paired real photograph. Here, Table~\ref{tab:res_control} summarizes this control and Table~\ref{tab:cross_rescontrol} gives its full matrices. Matching the compression alone does not reduce the gap between within-family and cross-family transfer, so the absence of resampling is what matters. The remaining ResNet50 gap comes mainly from SDXL~Turbo rather than from the architecture family: transfer between the two U-Net models (82.4 AUC) is even lower than across families (92.1). Under this control, CLIP's off-diagonal AUC rises to 98.1, while its off-diagonal accuracy remains at 82.3\%: ranking transfers across generators, the decision threshold does not.

\section{Validation of the Paired Design}
\label{sec:paired_design}

A concern in detection benchmarks is \textit{semantic shortcut learning}: any residual correlation between image content and class label lets a model classify based on objects or scenes rather than generative artifacts, and such correlations arise easily when the real and fake training subsets come from disjoint content pools. FakeFlickr's \textit{paired design} limits this risk by construction: every fake shares its prompt and reference with a real counterpart, so both classes are drawn from the same scenes. Captions do not equalize appearance or composition, but pairing prevents content shortcuts. The natural question is whether removing the pairing would cause models to exploit semantic shortcuts and inflate their apparent performance.

To assess this, we compare the standard \textit{mirror} scenario (the fully paired training set) with a \textit{distinct} scenario in which the real and fake training subsets consist of entirely disjoint image IDs, removing the 1:1 pairing while preserving the macro-semantic distribution. If detectors relied on semantic shortcuts, the \textit{distinct} setup should yield substantially higher AUC than the shortcut-free \textit{mirror} setup. For each scenario we train CLIP-based detectors on half of the training identifiers (\textit{mirror} uses the same half for both classes; \textit{distinct} assigns disjoint halves), over five random seeds, and evaluate the full $11 \times 11$ matrix of training and test configurations (five generator-vs-real, three inpainting-vs-real, three inpainting-vs-base) with the Area Under the ROC Curve (AUC); the per-run score is its mean. Because it averages in-distribution, cross-generator, and near-chance recursive-inpainting cells, its absolute level is well below the in-distribution accuracies of Table~\ref{tab:full_image_baselines}.

The difference is negligible: over five seeds, the \textit{distinct} scenario exceeds the \textit{mirror} scenario by only $+0.14$~pp mean AUC (95\% CI $-0.11$ to $+0.39$~pp), and an equivalence test (TOST, margin $\pm 1$~pp) confirms that the two are equivalent ($p = 0.0003$). On the edit-vs-base tasks, paired training is even better by 1.2--1.7~pp AUC. Detectors thus do not extract appreciable signal from semantic content even when given the opportunity, as long as the content does not correlate with the label.

This comparison cannot, however, reveal the value of pairing, because both scenarios draw their classes from the same pool of scenes. We therefore also train CLIP edit-vs-base detectors on unpaired splits in which content correlates with the label: images containing a ``scene'' entity (Flickr30k Entities) are over-represented in one class (0, 25, 50, or 100\% bias). At 100\% bias, the detectors reach AUC 86--88 on a test set with the same bias, but only 61--64 on the paired test set and 33--37 on a test set with reversed bias, whereas detectors trained on paired data give 77--79 on all three. An unpaired benchmark whose classes differ in content can thus report AUC 87 for a detector whose true edit detection is 63. Pairing prevents this and also makes small effects measurable, because each edit is compared with its own base rather than with a different scene.

\section{Inpainting Detection and Localization Results}
\label{sec:inpainting_results}

\begin{table*}[!t]
\centering
\setlength{\tabcolsep}{1.6pt}

{\small
\begin{tabular}{l ccc ccc ccc ccc ccc ccc}
\toprule
& \multicolumn{9}{c}{FLUX.1-Fill edits} & \multicolumn{9}{c}{SDXL-Inpainting edits} \\
\cmidrule(lr){2-10}\cmidrule(lr){11-19}
& \multicolumn{3}{c}{Real Rescaled} & \multicolumn{3}{c}{FLUX.1-dev} & \multicolumn{3}{c}{SD 3.5 Large} & \multicolumn{3}{c}{Real Rescaled} & \multicolumn{3}{c}{FLUX.1-dev} & \multicolumn{3}{c}{SD 3.5 Large} \\
\cmidrule(lr){2-4}\cmidrule(lr){5-7}\cmidrule(lr){8-10}\cmidrule(lr){11-13}\cmidrule(lr){14-16}\cmidrule(lr){17-19}
Detector & Acc & AUC & AP & Acc & AUC & AP & Acc & AUC & AP & Acc & AUC & AP & Acc & AUC & AP & Acc & AUC & AP \\
\midrule
ResNet50 & 69.3 & 77.0 & 77.2 & 93.2 & 98.3 & 98.3 & 92.8 & 98.1 & 98.1 & 69.0 & 76.0 & 76.8 & 91.5 & 97.5 & 97.5 & 91.3 & 97.9 & 97.8 \\
CLIP & 91.6 & 97.1 & 96.8 & 98.8 & 99.9 & 99.9 & 99.1 & 100.0 & 100.0 & 93.3 & 98.3 & 98.3 & 98.9 & 100.0 & 100.0 & 98.9 & 100.0 & 100.0 \\
LOTA (T) & 93.2 & 97.9 & 98.0 & 95.0 & 98.6 & 98.8 & 94.3 & 98.4 & 98.5 & 94.7 & 98.5 & 98.6 & 95.7 & 98.8 & 99.0 & 94.5 & 98.6 & 98.7 \\
UFD (T) & 66.7 & 84.7 & 85.1 & 69.3 & 97.8 & 97.6 & 79.4 & 98.4 & 98.4 & 88.8 & 97.4 & 97.5 & 71.1 & 98.1 & 98.0 & 83.2 & 98.6 & 98.6 \\
UFD (ZS) & 51.6 & 83.6 & 84.0 & 51.9 & 85.8 & 85.6 & 51.2 & 82.0 & 81.2 & 57.0 & 93.5 & 93.7 & 52.7 & 88.0 & 87.7 & 53.0 & 87.5 & 87.3 \\
CommFor (ZS) & 50.7 & 51.3 & 52.1 & 69.8 & 84.3 & 86.6 & 66.4 & 82.3 & 84.3 & 67.8 & 85.7 & 87.0 & 81.5 & 94.0 & 94.7 & 85.6 & 95.1 & 96.0 \\
AeroBlade (ZS) & 49.1 & 47.9 & 48.4 & 75.7 & 82.7 & 81.9 & 65.2 & 70.4 & 69.5 & 58.2 & 63.2 & 61.8 & 78.8 & 86.8 & 86.0 & 71.4 & 78.5 & 78.1 \\
DistilDIRE (ZS) & 50.2 & 50.5 & 49.2 & 50.3 & 35.0 & 39.1 & 50.3 & 40.6 & 44.1 & 50.2 & 42.8 & 44.1 & 50.2 & 43.5 & 42.8 & 50.3 & 39.2 & 43.5 \\
AIDE (ZS) & 49.2 & 52.2 & 50.5 & 69.0 & 96.0 & 94.1 & 60.3 & 93.9 & 90.8 & 52.2 & 63.8 & 59.0 & 62.6 & 95.5 & 92.6 & 58.8 & 94.4 & 90.8 \\
FreqNet (ZS) & 50.0 & 51.5 & 51.2 & 50.1 & 49.6 & 48.1 & 50.0 & 52.2 & 51.0 & 50.2 & 52.9 & 53.1 & 50.0 & 48.6 & 47.3 & 50.0 & 53.7 & 51.3 \\
NPR (ZS) & 49.6 & 48.7 & 49.0 & 49.2 & 27.1 & 39.0 & 49.5 & 38.4 & 43.3 & 49.4 & 41.8 & 45.0 & 49.2 & 23.5 & 38.4 & 49.8 & 32.1 & 41.1 \\
\bottomrule
\end{tabular}
}
\caption{Baseline inpainting detection (Acc, AUC, AP in \%; columns: editor and inpainted background) (vs.\ original real images) with 0.5 decision threshold (except AeroBlade, whose single global threshold is calibrated on the held-out validation split) on
a balanced test set of 1{,}000 real and 1{,}000 fake images from the Flickr30k Entities test split. Zero-shot detectors are evaluated on format-equalized (JPEG~q90) images. The real class consists of the original photographs, so the inpainted images differ from it also in preprocessing (Lanczos upsampling, lossless storage). The table thus measures end-to-end detectability, while Table~\ref{tab:iterative_forgery} isolates the inpainting signal itself.}
\label{tab:inpainting_baselines}
\end{table*}

The main text studies inpainting detection in two steps (Sections ``Inpainting Detection'' and ``Recursive Generative Inpainting Detection''). Its central result, Table~\ref{tab:iterative_forgery}, separates each inpainted image from its exact base image, so that only the edit distinguishes the two classes. This section contains the two supporting tables that did not fit in the main text: the end-to-end edit-vs-real benchmark that motivates this design (Table~\ref{tab:inpainting_baselines}), and the localization results of TruFor and FakeShield (Table~\ref{tab:trufor}). For each table we describe how it is constructed and which findings of the main text it supports.

\textbf{Setup.} In every inpainting subset, one entity per scene, grounded in the Flickr30k Entities annotations, is masked and regenerated from a rewritten caption phrase (e.g., ``cards'' $\to$ ``dice'') by FLUX.1-Fill-dev or SDXL-Inpainting (Table~\ref{tab:generation_hyperparams}). Each editor is applied to three backgrounds: \textit{Real Rescaled} (the photograph upsampled with Lanczos interpolation), FLUX.1-dev, and SD~3.5~Large; editing an already synthetic image is \textit{recursive generative inpainting}. ResNet50, CLIP, LOTA, and UFD are trained on each variant (T), and the other detectors are applied zero-shot (ZS) (Sections~\ref{sec:detectors} and~\ref{sec:training}). All test sets are balanced, with 1{,}000 images per class from the Flickr30k Entities test split.

\subsection{Edit-vs-Real Detection}
\label{sec:edit_vs_real}

Table~\ref{tab:inpainting_baselines} uses the original real photographs as the real class, as in an end-to-end deployment. Zero-shot DistilDIRE, FreqNet, and NPR stay near chance; On FLUX.1-Fill edits, AeroBlade and AIDE reach moderate accuracy only on synthetic backgrounds (up to 75.7\% and 69.0\%) and fail on real ones (about 49\%). Compared with the full-image results (Table~\ref{tab:full_image_baselines}), inpainting a generated image slightly reduces its detectability (CommFor by 3.0--3.3~pp, AeroBlade by 1.7--3.3~pp; significant, see Table~\ref{tab:wilcoxon_decline}), so an edit-vs-real score mainly reflects the base image.

The high accuracies of the trained detectors on \textit{Real Rescaled} backgrounds (up to 93.2\% for LOTA on FLUX.1-Fill edits) are largely a preprocessing artifact, because the two classes also differ in upsampling and storage format. Against identically rescaled but unedited photographs (the background-matched control in the first row of Table~\ref{tab:iterative_forgery}), LOTA drops to 54.5\%. This is why the main text measures the inpainting signal with the edit-vs-base protocol: there, the accuracy of all trained detectors on FLUX.1-Fill edits falls to 52.3--74.1\%, and it is lowest on FLUX.1-dev backgrounds.

\subsection{Localization}
\label{sec:localization}

Localization models must also output a pixel mask of the edited region. Table~\ref{tab:trufor} evaluates TruFor~\cite{guillaro2023trufor} zero-shot and after fine-tuning on FakeFlickr edits (on all training edits of one editor or on only 1k of them). Additonally FakeShield~\cite{xuFakeShieldExplainableImage2025} was evaluated zero-shot.

\begin{table}[!htb]
\centering
\setlength{\tabcolsep}{3.5pt}
{\small
\begin{tabular}{l l c c c}
\toprule
Model (training edits) & Test & Real & FLUX & SD 3.5 \\
\midrule
TruFor, zero-shot & FF & 49.3/49.1 & 50.3/49.9 & 49.4/50.3 \\
 & SX & 34.5/42.9 & 34.7/49.1 & 48.9/50.4 \\
\midrule
TruFor FT, FF (all) & FF & 100.0/97.9 & 84.9/86.2 & 99.6/97.2 \\
 & SX & 99.6/76.4 & 36.7/51.7 & 84.7/54.2 \\
TruFor FT, SX (all) & SX & 99.6/92.3 & 89.7/81.7 & 97.3/88.1 \\
 & FF & 96.7/87.8 & 56.0/56.7 & 67.1/64.8 \\
\midrule
TruFor FT, FF (1k) & FF & 99.9/96.1 & 80.4/74.0 & 99.3/94.1 \\
 & SX & 97.7/74.0 & 47.6/57.3 & 83.2/53.6 \\
TruFor FT, SX (1k) & SX & 99.4/87.3 & 75.6/66.9 & 93.7/82.3 \\
 & FF & 96.2/84.7 & 56.1/61.7 & 59.2/62.3 \\
\bottomrule
\end{tabular}
}
\caption{Localization models on edit-vs-base data: image-level detection AUC / pixel-level F1 (best threshold) in \% per background. FF: FLUX.1-Fill; SX: SDXL-Inpainting; FT: fine-tuned on all training edits of one editor or on 1k edits.}
\label{tab:trufor}
\end{table}

Zero-shot, both models fail: TruFor is at chance on FLUX.1-Fill edits (AUC 49.3--50.3) and below chance on SDXL-Inpainting edits over real and FLUX.1-dev backgrounds, and FakeShield~\cite{xuFakeShieldExplainableImage2025} reaches only 1 mIoU, although both reproduce their published results on DSO-1 (see the main text). Fine-tuning on the edits of one editor restores detection on real and SD~3.5~Large backgrounds (AUC 97.3--100.0) but not on FLUX.1-dev backgrounds (84.9 and 89.7), mirroring the classification results; training on only 1k edits lowers these values further (80.4 and 75.6). Transfer between the editors works only on real backgrounds (AUC 96.7--99.6) and fails on FLUX.1-dev backgrounds (36.7 and 56.0). Both the zero-shot TruFor-vs-FakeShield gap and TruFor's fine-tuning gain are statistically significant (Table~\ref{tab:wilcoxon_localization}).

\FloatBarrier
\section{Statistical Significance Tests}
\label{sec:significance_testing}

To confirm that the detectability declines and comparisons discussed in the main text reflect a systematic effect rather than an artifact of averaging, we run a paired Wilcoxon signed-rank test (two-sided) on per-image scores for every claim of this kind. Pairing is by shared image identifier, so each test compares the same underlying photograph under two conditions. For the zero-shot detectors both conditions are scored by the same loaded model; for the trained detectors each condition is scored by its own diagonally fine-tuned checkpoint, following the evaluation protocol of the corresponding tables, so those comparisons measure a change in the detection task rather than the robustness of a single fixed model. This only requires per-image scores from a single evaluation run and does not depend on the mirror/distinct study's multi-seed design. All $N=1{,}000$ pairs come from the balanced test split used throughout the paper.

\subsubsection{Full-Image vs.\ Inpainting-Background Comparison} Table~\ref{tab:wilcoxon_decline} tests, for every classifier detector, whether its full-image score (Table~\ref{tab:full_image_baselines}) differs significantly from its inpainting-background score (Table~\ref{tab:inpainting_baselines}) on the same underlying image, for the FLUX.1-dev and SD~3.5~Large generators. The test is two-sided, so significance alone does not imply a drop; arrows in Table~\ref{tab:wilcoxon_decline} give the direction of each significant mean-score shift while Table~\ref{tab:acc_delta} gives the actual score changes. The declines discussed in the main text are statistically confirmed: CommFor and AeroBlade score significantly lower on inpainting backgrounds ($p<10^{-7}$ on both generators), and CLIP shows the same downward direction. The remaining significant differences are not uniformly declines --- UFD (zero-shot and trained) scores significantly \emph{higher} on inpainting backgrounds on both generators, while AIDE, DistilDIRE, and LOTA (Trained) shift in opposite directions on the two generators, and FreqNet increases slightly on FLUX.1-dev only --- consistent with the added FLUX.1-Fill pass contributing artifacts of its own that some detectors pick up. 
The above results extend the main text's statistical claims concerning CommFor and AeroBlade. NPR and ResNet50 show no significant difference on either generator, consistent with the near-chance or already-saturated detectors that have little signal left to lose. Per-cell mean scores accompany the per-image data in the released code.
\begin{table}[!htb]
\centering
\setlength{\tabcolsep}{3pt}
{\small
\begin{tabular}{l c c}
\toprule
Detector & $p$ (FLUX.1-dev) & $p$ (SD 3.5 Large) \\
\midrule
CommFor & $5.5\times10^{-20}$\,$\downarrow$ & $5.7\times10^{-8}$\,$\downarrow$ \\
AeroBlade & $5.5\times10^{-64}$\,$\downarrow$ & $2.3\times10^{-89}$\,$\downarrow$ \\
AIDE & $1.3\times10^{-3}$\,$\downarrow$ & $2.1\times10^{-6}$\,$\uparrow$ \\
DistilDIRE & $4.6\times10^{-11}$\,$\downarrow$ & $2.1\times10^{-11}$\,$\uparrow$ \\
FreqNet & $2.6\times10^{-4}$\,$\uparrow$ & $9.0\times10^{-2}$ \\
NPR & $8.8\times10^{-1}$ & $5.6\times10^{-1}$ \\
LOTA (Trained) & $1.9\times10^{-38}$\,$\uparrow$ & $2.4\times10^{-2}$\,$\downarrow$ \\
UFD (Zero-shot) & $1.2\times10^{-9}$\,$\uparrow$ & $2.4\times10^{-4}$\,$\uparrow$ \\
UFD (Trained) & $8.5\times10^{-16}$\,$\uparrow$ & $8.1\times10^{-22}$\,$\uparrow$ \\
ResNet50 & $6.9\times10^{-2}$ & $5.7\times10^{-2}$ \\
CLIP & $4.8\times10^{-49}$\,$\downarrow$ & $3.2\times10^{-69}$\,$\downarrow$ \\
\bottomrule
\end{tabular}
}
\caption{Paired two-sided Wilcoxon signed-rank test, full-image vs.\ inpainting-background score ($N=1{,}000$ pairs per cell). Arrows give the direction of the mean-score change from full-image to inpainting-background for differences at significance levels listed in the table which are lower than 0.05 ($\downarrow$ denotes lower score on inpainting backgrounds, i.e., reduced detectability).}
\label{tab:wilcoxon_decline}
\end{table}
\begin{table}[!htb]
\centering
\setlength{\tabcolsep}{3pt}
{\small
\begin{tabular}{l c c}
\toprule
Detector & FLUX.1-dev & SD 3.5 Large \\
\midrule
CommFor & 47.6 $\to$ 41.0 ($-$6.6) & 40.2 $\to$ 34.2 ($-$6.0) \\
AeroBlade & 81.9 $\to$ 78.5 ($-$3.4) & 64.0 $\to$ 57.5 ($-$6.5) \\
AIDE & 43.8 $\to$ 39.5 ($-$4.3) & 16.7 $\to$ 22.1 ($+$5.4) \\
DistilDIRE & 99.9 $\to$ 99.8 ($-$0.1) & 99.8 $\to$ 99.8 ($0.0$) \\
FreqNet & 0.1 $\to$ 0.2 ($+$0.1) & 0.1 $\to$ 0.2 ($+$0.1) \\
NPR & 0.3 $\to$ 0.1 ($-$0.2) & 0.8 $\to$ 0.7 ($-$0.1) \\
LOTA (Trained) & 95.2 $\to$ 95.8 ($+$0.6) & 95.2 $\to$ 94.9 ($-$0.3) \\
UFD (Zero-shot) & 2.3 $\to$ 3.9 ($+$1.6) & 1.3 $\to$ 2.4 ($+$1.1) \\
UFD (Trained) & 31.5 $\to$ 38.8 ($+$7.3) & 48.2 $\to$ 59.3 ($+$11.1) \\
ResNet50 & 95.2 $\to$ 94.5 ($-$0.7) & 95.1 $\to$ 91.6 ($-$3.5) \\
CLIP & 98.9 $\to$ 98.6 ($-$0.3) & 99.7 $\to$ 98.5 ($-$1.2) \\
\bottomrule
\end{tabular}
}
\caption{Detection rate on the fake class (\%; share of fake images classified as fake at the 0.5 threshold, AeroBlade at its validation-calibrated threshold) from full-image to inpainting-background evaluation ($\Delta$ in percentage points), computed from the per-image data in the released code. For the trained detectors each condition is scored by its own diagonally fine-tuned checkpoint.}
\label{tab:acc_delta}
\end{table}

\subsubsection{Recursive Generative Inpainting Localization} Table~\ref{tab:wilcoxon_localization} tests the two claims about TruFor and FakeShield in the ``Recursive generative inpainting detection'' subsection: (i) fine-tuning improves TruFor's per-image IoU, and (ii) TruFor's zero-shot per-image IoU exceeds FakeShield's, on each of the three inpainting backgrounds (Real Rescaled, FLUX.1-dev, SD~3.5~Large). Both claims are significant at $p<10^{-150}$ on every background.
\begin{table}[!htb]
\centering
\setlength{\tabcolsep}{3pt}
{\small
\begin{tabular}{l c c}
\toprule
Background & \makecell{TruFor: zero-shot\\vs.\ fine-tuned} & \makecell{Zero-shot: TruFor\\vs.\ FakeShield} \\
\midrule
Real Rescaled & $2.2\times10^{-164}$ & $1.1\times10^{-157}$ \\
FLUX.1-dev & $6.0\times10^{-161}$ & $1.5\times10^{-161}$ \\
SD 3.5 Large & $6.8\times10^{-164}$ & $3.8\times10^{-158}$ \\
\bottomrule
\end{tabular}
}
\caption{Paired Wilcoxon signed-rank test, localization IoU ($N=1{,}000$ pairs per cell).}
\label{tab:wilcoxon_localization}
\end{table}

Code and per-image data for all tests are included in the released code, in the \texttt{significance\_tests/} folder.

\FloatBarrier
\section{Additional Example Scenes from the FakeFlickr Dataset}

To complement 
Fig.~\ref{fig:dataset_samples}, this section presents four further scenes --- examples from our FakeFlickr dataset --- across all nine image variants. In each figure, panel~(a) is the Flickr30k photograph, (b)--(f) are the full-image mirrors generated from \emph{its own caption}, and (g)--(i) are the Flux Fill variants, in which the same caption entity is masked and repainted in the real, FLUX.1-dev, and SD~3.5~Large base images, respectively. The properties discussed below hold across all four examples.

\subsubsection{Paired Design} 
\begin{figure}[h]
\centering
    \begin{subfigure}[b]{0.325\columnwidth}
        \centering
        \includegraphics[width=\textwidth]{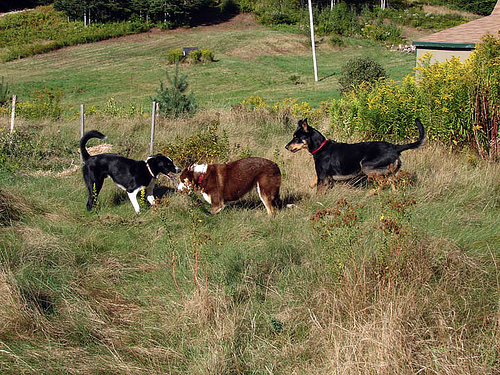}
        \caption{Real (Flickr30k)}
        \label{fig:additional_dogscats_0}
    \end{subfigure}
    \hfill
    \begin{subfigure}[b]{0.325\columnwidth}
        \centering
        \includegraphics[width=\textwidth]{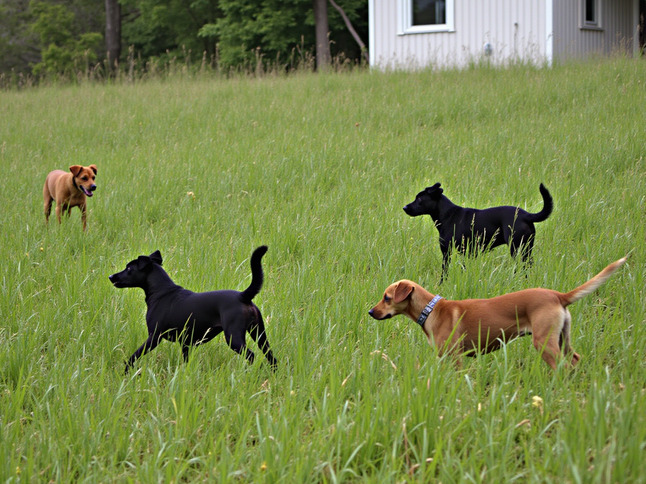}
        \caption{FLUX.1-dev}
        \label{fig:additional_dogscats_1}
    \end{subfigure}
    \hfill
    \begin{subfigure}[b]{0.325\columnwidth}
        \centering
        \includegraphics[width=\textwidth]{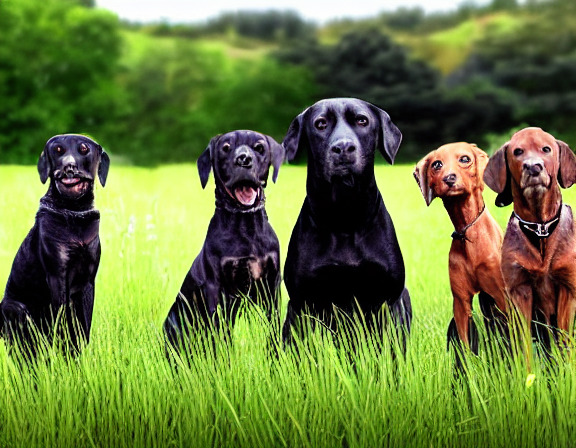}
        \caption{SD 1.5}
        \label{fig:additional_dogscats_2}
    \end{subfigure}

    \vspace{0.3em}

    \begin{subfigure}[b]{0.325\columnwidth}
        \centering
        \includegraphics[width=\textwidth]{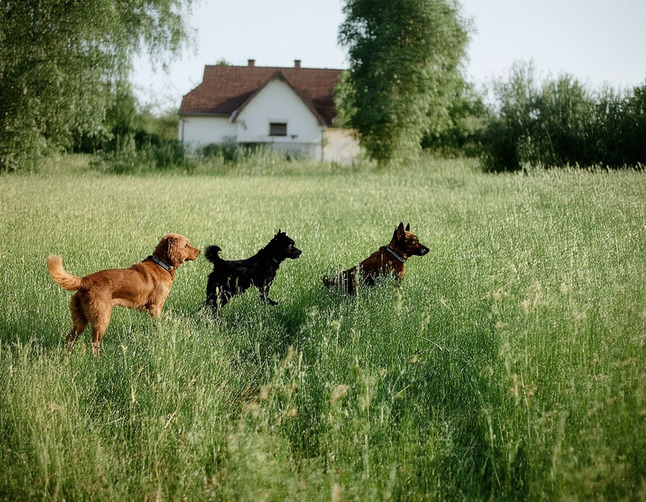}
        \caption{SD 3.5 Large}
        \label{fig:additional_dogscats_3}
    \end{subfigure}
    \hfill
    \begin{subfigure}[b]{0.325\columnwidth}
        \centering
        \includegraphics[width=\textwidth]{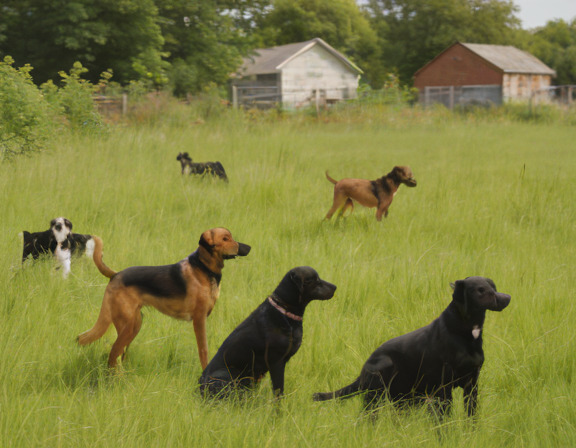}
        \caption{SDXL Turbo}
        \label{fig:additional_dogscats_4}
    \end{subfigure}
    \hfill
    \begin{subfigure}[b]{0.325\columnwidth}
        \centering
        \includegraphics[width=\textwidth]{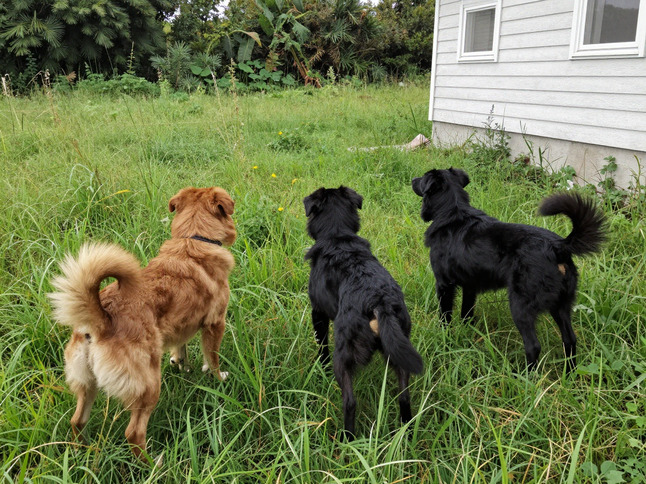}
        \caption{Z-Image Turbo}
        \label{fig:additional_dogscats_5}
    \end{subfigure}

    \vspace{0.3em}

    \begin{subfigure}[b]{0.325\columnwidth}
        \centering
        \includegraphics[width=\textwidth]{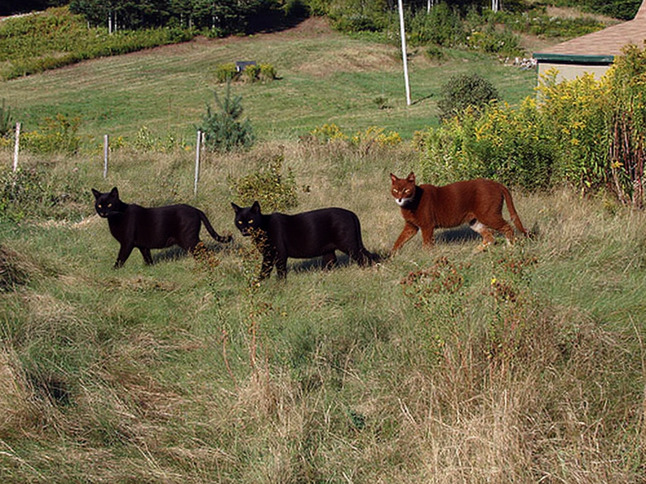}
        \caption{Flux Fill $\to$ Real}
        \label{fig:additional_dogscats_6}
    \end{subfigure}
    \hfill
    \begin{subfigure}[b]{0.325\columnwidth}
        \centering
        \includegraphics[width=\textwidth]{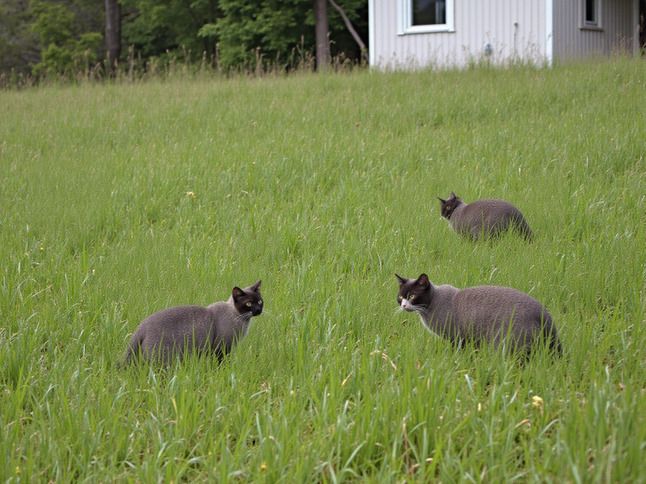}
        \caption{Flux Fill $\to$ FLUX}
        \label{fig:additional_dogscats_7}
    \end{subfigure}
    \hfill
    \begin{subfigure}[b]{0.325\columnwidth}
        \centering
        \includegraphics[width=\textwidth]{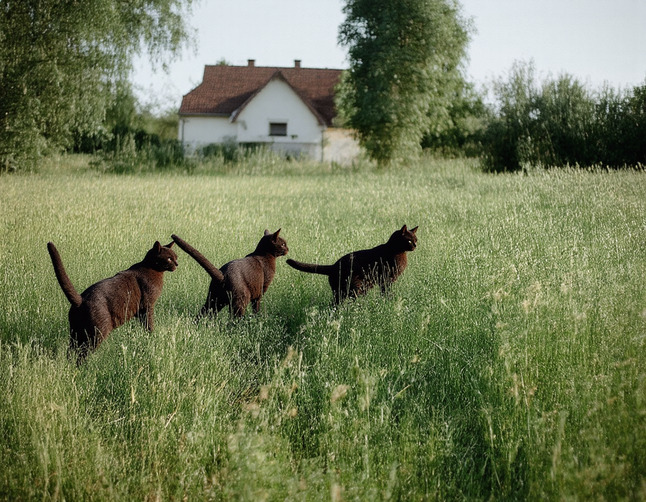}
        \caption{Flux Fill $\to$ SD 3.5}
        \label{fig:additional_dogscats_8}
    \end{subfigure}
    \caption{Additional example scene from the FakeFlickr dataset. The original caption was ``Three dogs, two black one brown, are playing in a grass field.''; in the inpainting variants, ``Three dogs'' is replaced with ``Three cats''.}
    \label{fig:additional_dogscats}
\end{figure}

Within every figure all nine panels depict the same caption, in the same content domain and at comparable resolution and aspect ratio. Therefore, class membership carries no semantic information: a detector cannot separate real from fake by recognizing \emph{what} is shown; only traces of the generation process remain usable. Prompt following still varies between models --- object counts drift in Fig.~\ref{fig:additional_dogscats}, and the subject is duplicated in Fig.~\ref{fig:additional_sleepingchair}f --- but this affects composition within a scene, not the scene category, so the semantic control is preserved.

\subsubsection{Generator Diversity} 
\begin{figure}[h]
\centering
    \begin{subfigure}[b]{0.325\columnwidth}
        \centering
        \includegraphics[width=\textwidth]{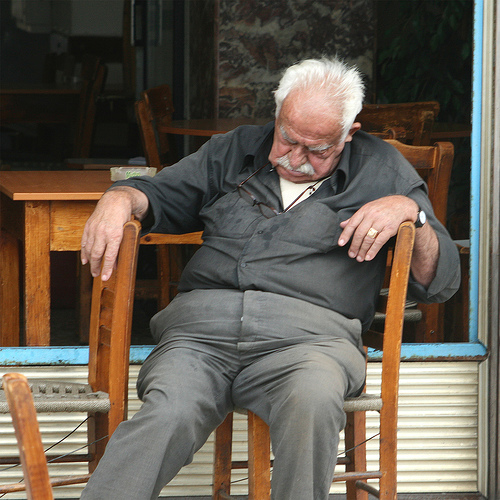}
        \caption{Real (Flickr30k)}
        \label{fig:additional_sleepingchair_0}
    \end{subfigure}
    \hfill
    \begin{subfigure}[b]{0.325\columnwidth}
        \centering
        \includegraphics[width=\textwidth]{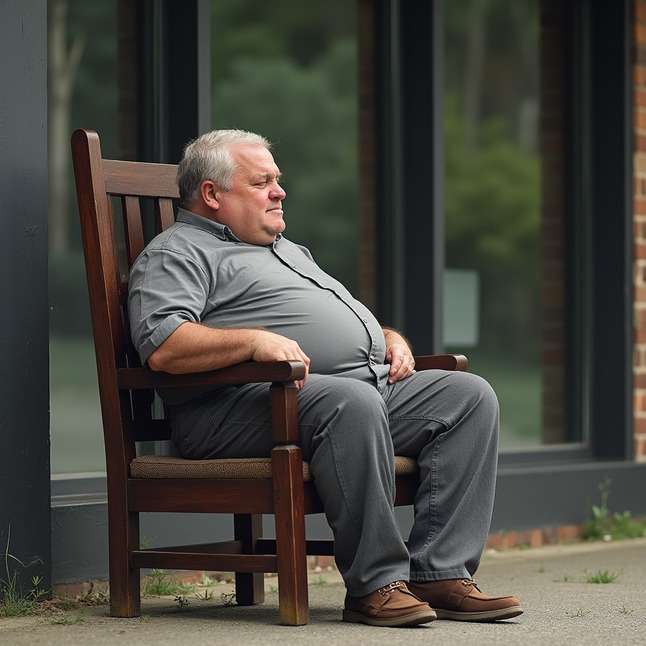}
        \caption{FLUX.1-dev}
        \label{fig:additional_sleepingchair_1}
    \end{subfigure}
    \hfill
    \begin{subfigure}[b]{0.325\columnwidth}
        \centering
        \includegraphics[width=\textwidth]{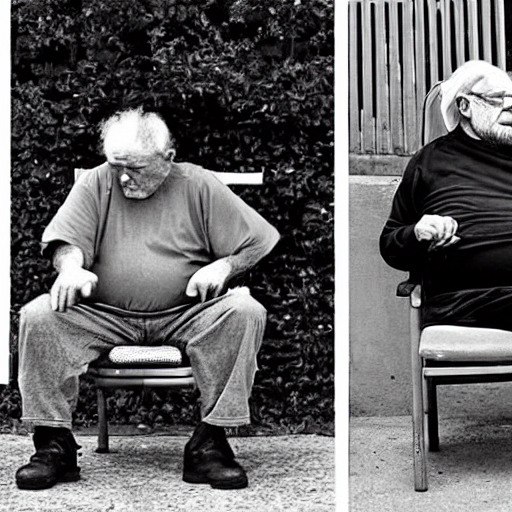}
        \caption{SD 1.5}
        \label{fig:additional_sleepingchair_2}
    \end{subfigure}

    \vspace{0.3em}

    \begin{subfigure}[b]{0.325\columnwidth}
        \centering
        \includegraphics[width=\textwidth]{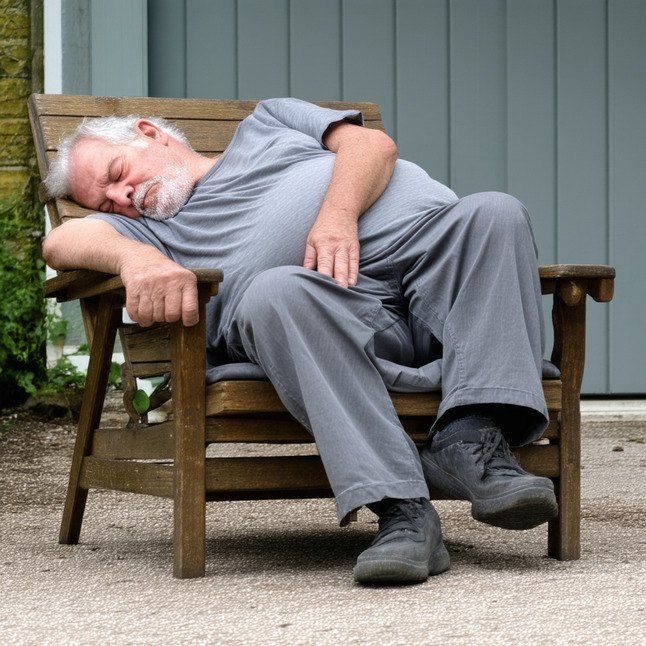}
        \caption{SD 3.5 Large}
        \label{fig:additional_sleepingchair_3}
    \end{subfigure}
    \hfill
    \begin{subfigure}[b]{0.325\columnwidth}
        \centering
        \includegraphics[width=\textwidth]{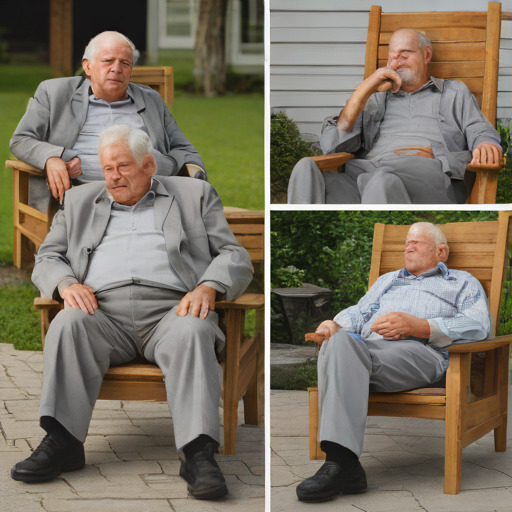}
        \caption{SDXL Turbo}
        \label{fig:additional_sleepingchair_4}
    \end{subfigure}
    \hfill
    \begin{subfigure}[b]{0.325\columnwidth}
        \centering
        \includegraphics[width=\textwidth]{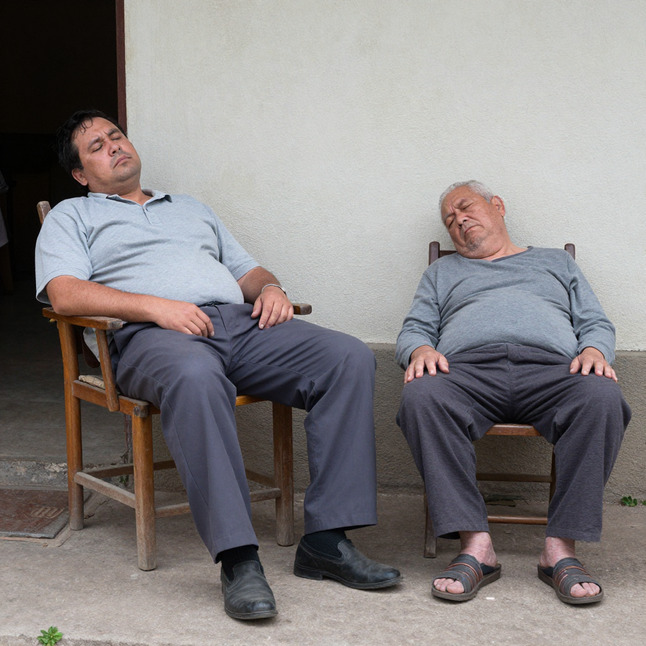}
        \caption{Z-Image Turbo}
        \label{fig:additional_sleepingchair_5}
    \end{subfigure}

    \vspace{0.3em}

    \begin{subfigure}[b]{0.325\columnwidth}
        \centering
        \includegraphics[width=\textwidth]{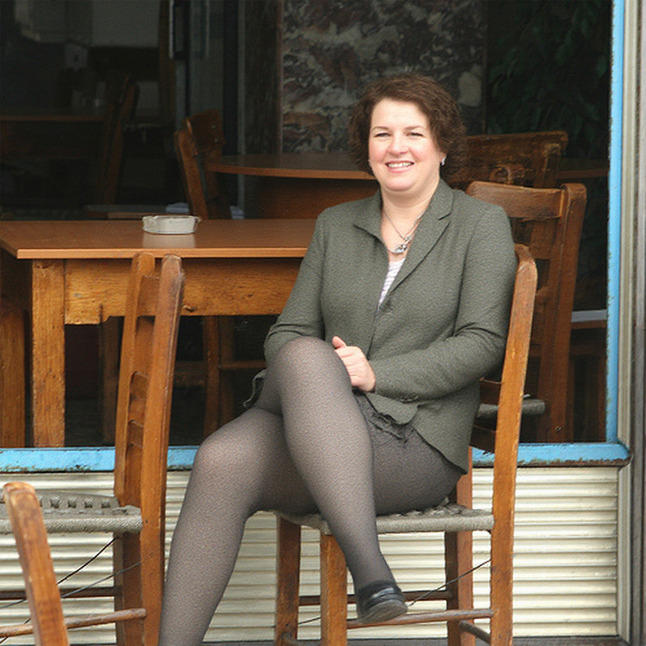}
        \caption{Flux Fill $\to$ Real}
        \label{fig:additional_sleepingchair_6}
    \end{subfigure}
    \hfill
    \begin{subfigure}[b]{0.325\columnwidth}
        \centering
        \includegraphics[width=\textwidth]{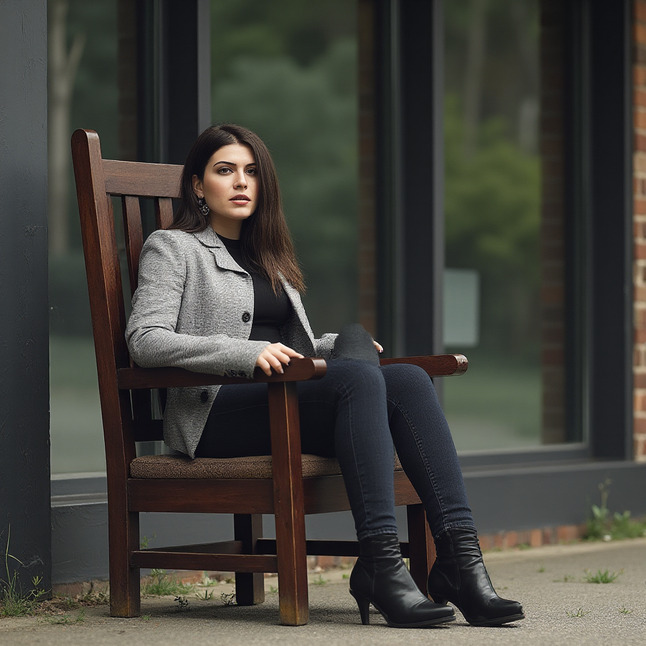}
        \caption{Flux Fill $\to$ FLUX}
        \label{fig:additional_sleepingchair_7}
    \end{subfigure}
    \hfill
    \begin{subfigure}[b]{0.325\columnwidth}
        \centering
        \includegraphics[width=\textwidth]{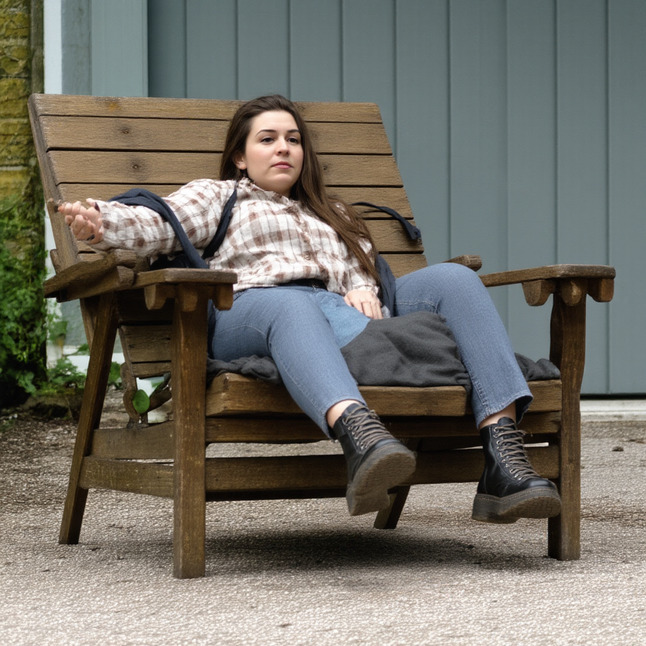}
        \caption{Flux Fill $\to$ SD 3.5}
        \label{fig:additional_sleepingchair_8}
    \end{subfigure}
    \caption{Additional example scene from the FakeFlickr dataset. The original caption was ``A man in a gray shirt and gray pants is sleeping outside in a wooden chair.''; in the inpainting variants, ``A man'' is replaced with ``A woman''.}
    \label{fig:additional_sleepingchair}
\end{figure}

The five generators fail in qualitatively different ways, and the benchmark is built to cover this spectrum of failure modes. SD~1.5 and SDXL Turbo sometimes fail at the level of image \emph{structure}, returning multi-panel collages (Fig.~\ref{fig:additional_sleepingchair}c,e; Fig.~\ref{fig:additional_dogleash}c), mangled faces and hands, and confident but meaningless lettering (Fig.~\ref{fig:additional_farmvan}c,e). FLUX.1-dev, SD~3.5~Large and Z-Image Turbo are more photorealistic at the pixel level, but can still deviate from the caption semantically (Fig.~\ref{fig:additional_dogscats}b). A benchmark restricted to the older U-Net models would overstate detector maturity. The cross-generator generalization gap reported in the main paper becomes visible precisely because FakeFlickr spans different model families: the older U-Net generators and the modern flow-matching, MMDiT and distilled few-step models; as the resolution control shows (Table~\ref{tab:res_control}), much of this gap is tied to the models' different native resolutions rather than to the architecture family itself.

\subsubsection{Entity-Level Inpainting} 
\begin{figure}[h]
\centering
    \begin{subfigure}[b]{0.325\columnwidth}
        \centering
        \includegraphics[width=\textwidth]{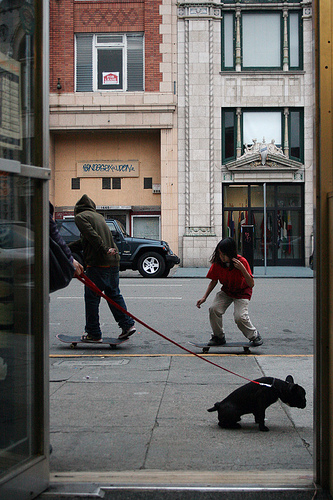}
        \caption{Real (Flickr30k)}
        \label{fig:additional_dogleash_0}
    \end{subfigure}
    \hfill
    \begin{subfigure}[b]{0.325\columnwidth}
        \centering
        \includegraphics[width=\textwidth]{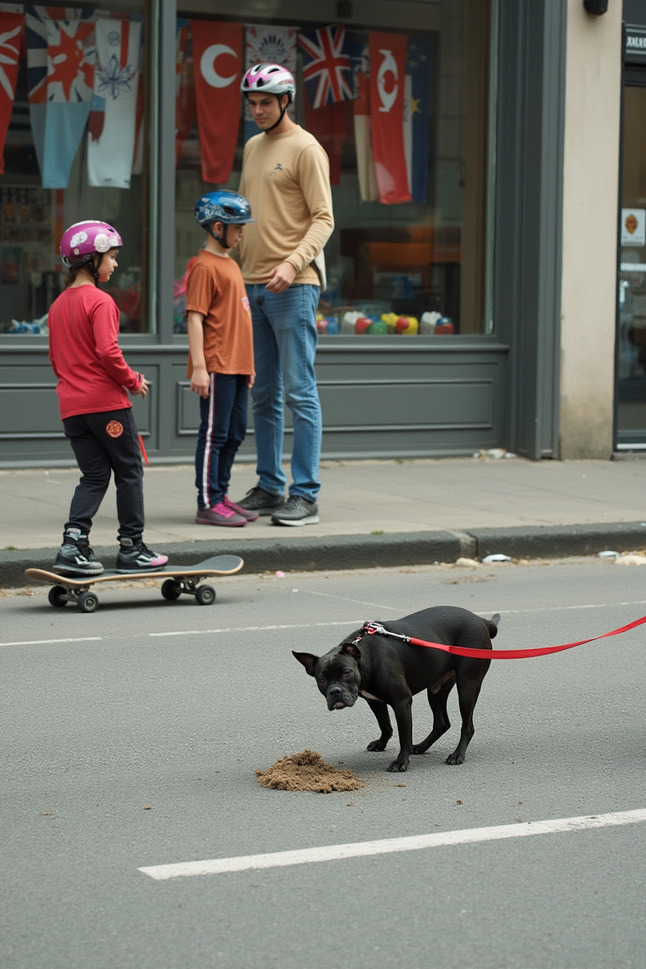}
        \caption{FLUX.1-dev}
        \label{fig:additional_dogleash_1}
    \end{subfigure}
    \hfill
    \begin{subfigure}[b]{0.325\columnwidth}
        \centering
        \includegraphics[width=\textwidth]{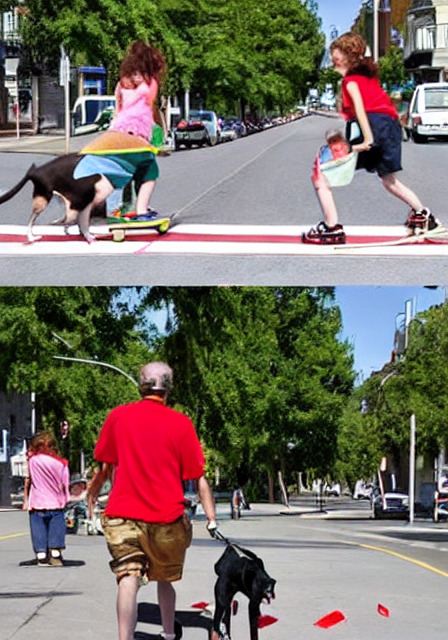}
        \caption{SD 1.5}
        \label{fig:additional_dogleash_2}
    \end{subfigure}

    \vspace{0.3em}

    \begin{subfigure}[b]{0.325\columnwidth}
        \centering
        \includegraphics[width=\textwidth]{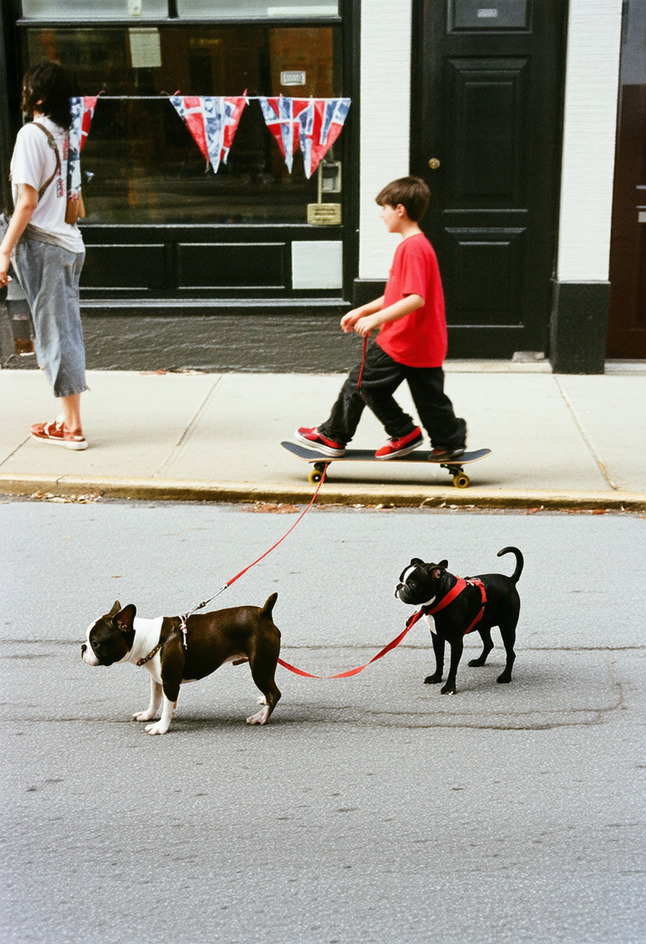}
        \caption{SD 3.5 Large}
        \label{fig:additional_dogleash_3}
    \end{subfigure}
    \hfill
    \begin{subfigure}[b]{0.325\columnwidth}
        \centering
        \includegraphics[width=\textwidth]{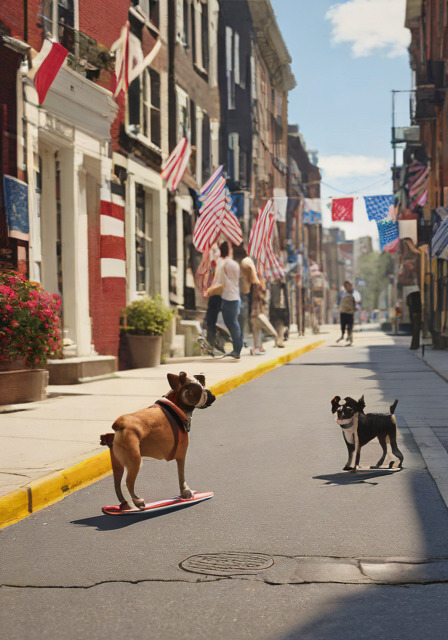}
        \caption{SDXL Turbo}
        \label{fig:additional_dogleash_4}
    \end{subfigure}
    \hfill
    \begin{subfigure}[b]{0.325\columnwidth}
        \centering
        \includegraphics[width=\textwidth]{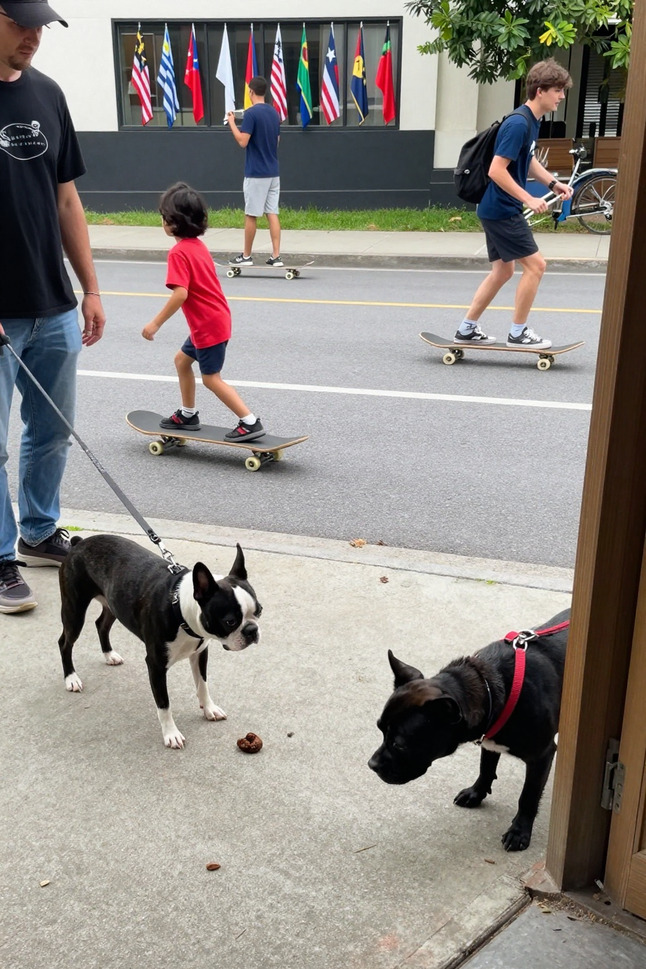}
        \caption{Z-Image Turbo}
        \label{fig:additional_dogleash_5}
    \end{subfigure}

    \vspace{0.3em}

    \begin{subfigure}[b]{0.325\columnwidth}
        \centering
        \includegraphics[width=\textwidth]{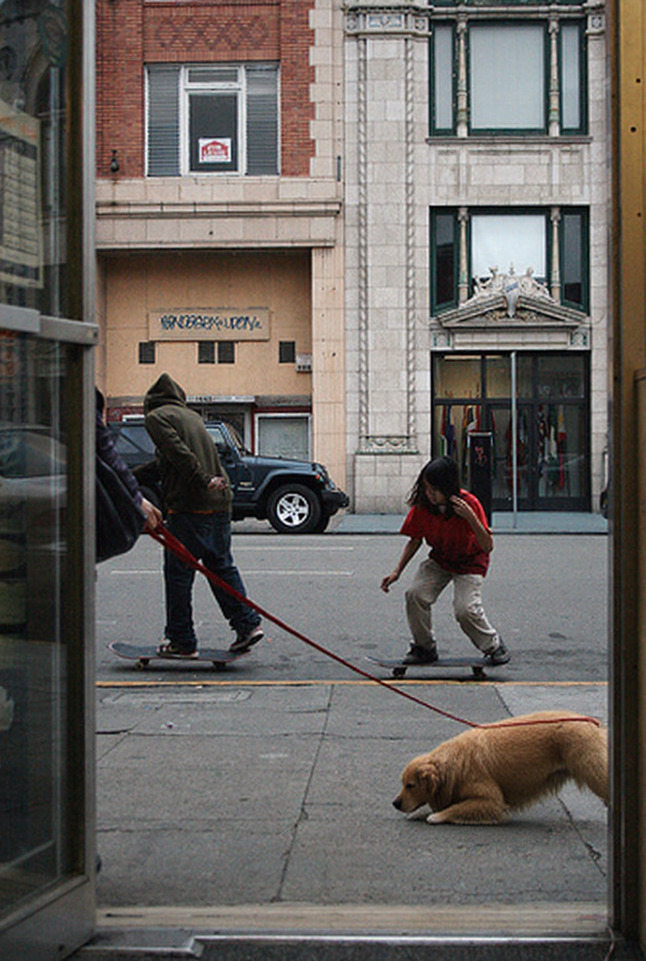}
        \caption{Flux Fill $\to$ Real}
        \label{fig:additional_dogleash_6}
    \end{subfigure}
    \hfill
    \begin{subfigure}[b]{0.325\columnwidth}
        \centering
        \includegraphics[width=\textwidth]{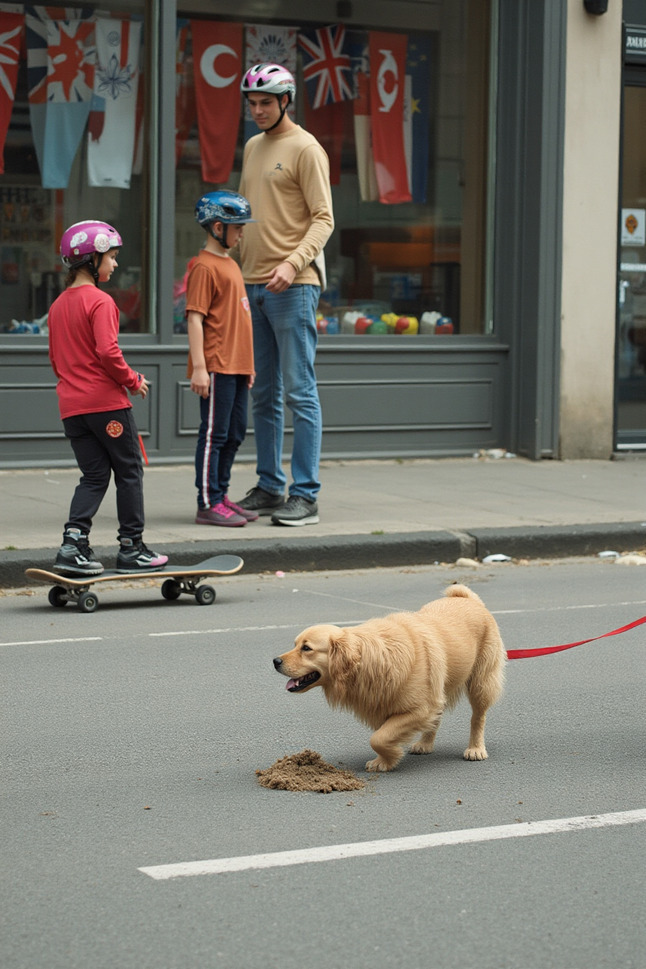}
        \caption{Flux Fill $\to$ FLUX}
        \label{fig:additional_dogleash_7}
    \end{subfigure}
    \hfill
    \begin{subfigure}[b]{0.325\columnwidth}
        \centering
        \includegraphics[width=\textwidth]{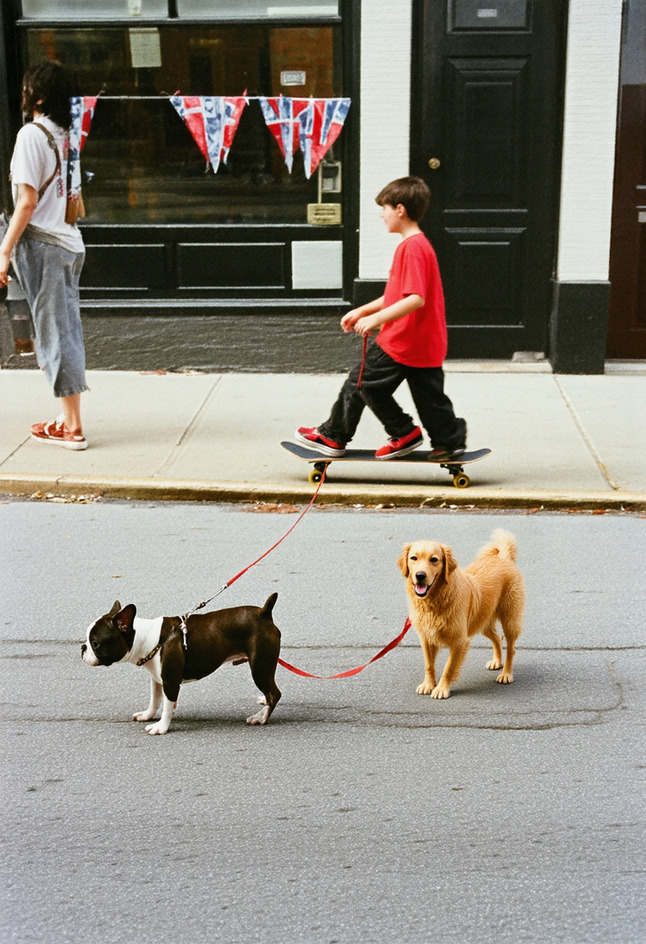}
        \caption{Flux Fill $\to$ SD 3.5}
        \label{fig:additional_dogleash_8}
    \end{subfigure}
    \caption{Additional example scene from the FakeFlickr dataset. The original caption was ``Two young people riding skateboards pass by in the street as a black dog on a red leash stops in a doorway and squats down on the sidewalk.''; in the inpainting variants, ``a black dog'' is replaced with ``a golden retriever''.}
    \label{fig:additional_dogleash}
\end{figure}

\begin{figure}[h]
\centering
    \begin{subfigure}[b]{0.325\columnwidth}
        \centering
        \includegraphics[width=\textwidth]{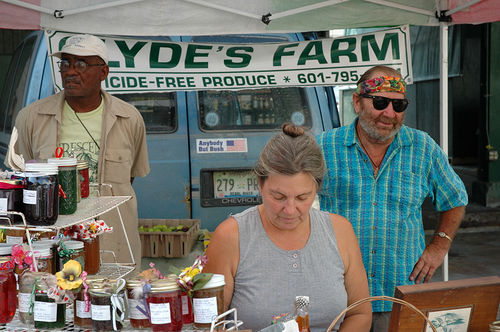}
        \caption{Real (Flickr30k)}
        \label{fig:additional_farmvan_0}
    \end{subfigure}
    \hfill
    \begin{subfigure}[b]{0.325\columnwidth}
        \centering
        \includegraphics[width=\textwidth]{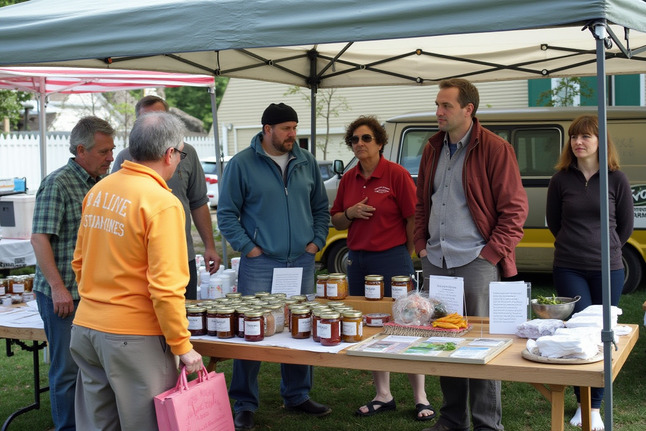}
        \caption{FLUX.1-dev}
        \label{fig:additional_farmvan_1}
    \end{subfigure}
    \hfill
    \begin{subfigure}[b]{0.325\columnwidth}
        \centering
        \includegraphics[width=\textwidth]{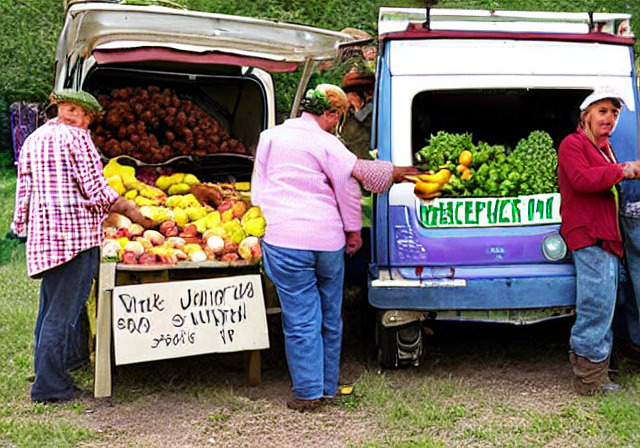}
        \caption{SD 1.5}
        \label{fig:additional_farmvan_2}
    \end{subfigure}

    \vspace{0.3em}

    \begin{subfigure}[b]{0.325\columnwidth}
        \centering
        \includegraphics[width=\textwidth]{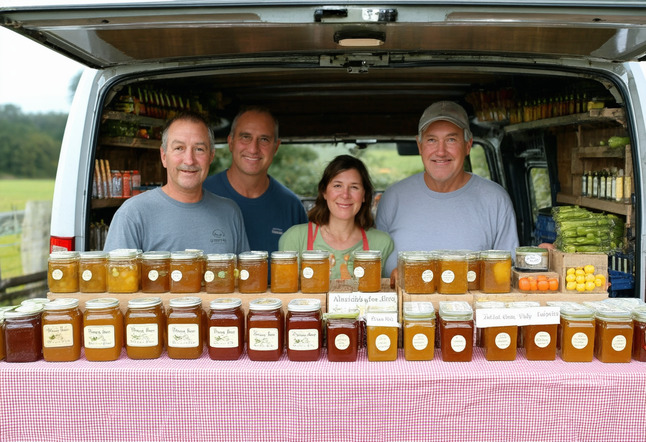}
        \caption{SD 3.5 Large}
        \label{fig:additional_farmvan_3}
    \end{subfigure}
    \hfill
    \begin{subfigure}[b]{0.325\columnwidth}
        \centering
        \includegraphics[width=\textwidth]{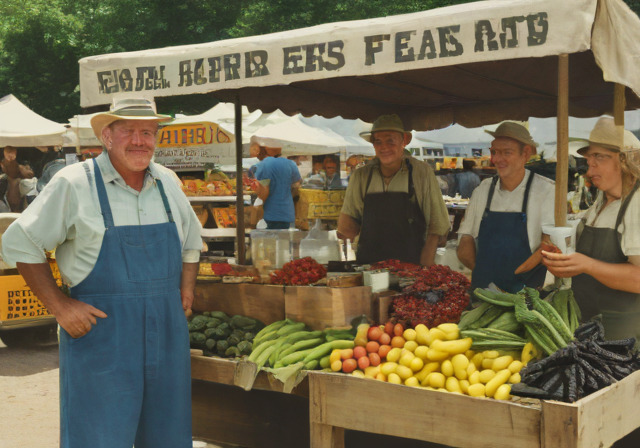}
        \caption{SDXL Turbo}
        \label{fig:additional_farmvan_4}
    \end{subfigure}
    \hfill
    \begin{subfigure}[b]{0.325\columnwidth}
        \centering
        \includegraphics[width=\textwidth]{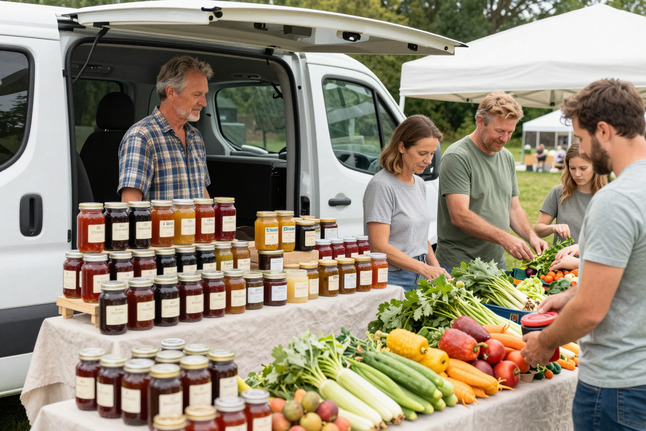}
        \caption{Z-Image Turbo}
        \label{fig:additional_farmvan_5}
    \end{subfigure}

    \vspace{0.3em}

    \begin{subfigure}[b]{0.325\columnwidth}
        \centering
        \includegraphics[width=\textwidth]{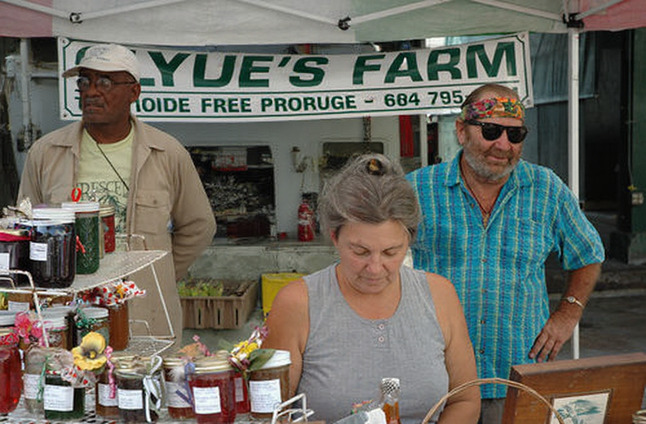}
        \caption{Flux Fill $\to$ Real}
        \label{fig:additional_farmvan_6}
    \end{subfigure}
    \hfill
    \begin{subfigure}[b]{0.325\columnwidth}
        \centering
        \includegraphics[width=\textwidth]{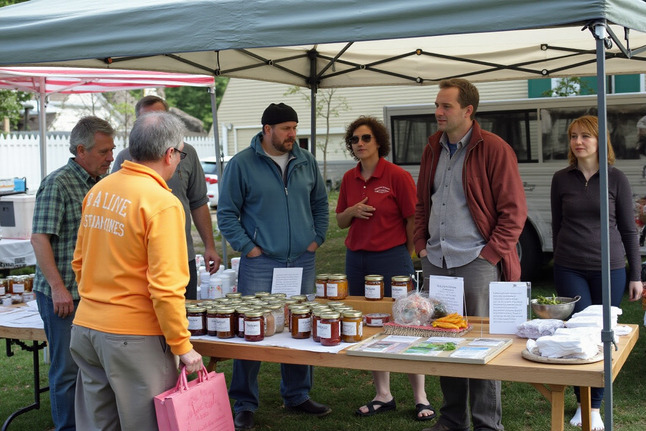}
        \caption{Flux Fill $\to$ FLUX}
        \label{fig:additional_farmvan_7}
    \end{subfigure}
    \hfill
    \begin{subfigure}[b]{0.325\columnwidth}
        \centering
        \includegraphics[width=\textwidth]{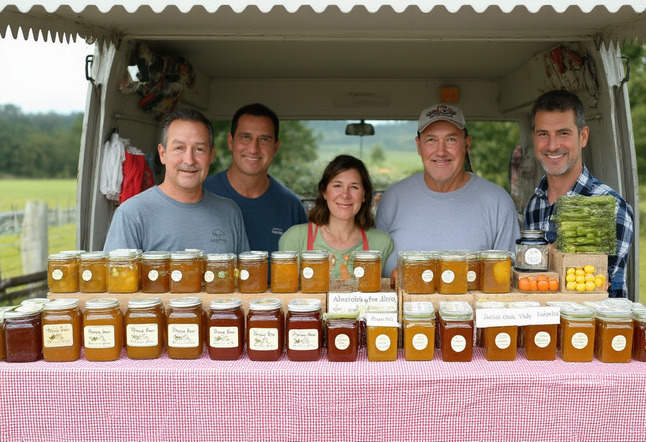}
        \caption{Flux Fill $\to$ SD 3.5}
        \label{fig:additional_farmvan_8}
    \end{subfigure}
    \caption{Additional example scene from the FakeFlickr dataset. The original caption was ``Farmer's selling preserves out of a van.''; in the inpainting variants, ``a van'' is replaced with ``a food truck''.}
    \label{fig:additional_farmvan}
\end{figure}

The manipulated region is not an arbitrary shape but a phrase grounded in the Flickr30k entity annotations, rewritten to a plausible alternative (e.g., ``a black dog'' $\to$ ``a golden retriever'' in Fig.~\ref{fig:additional_dogleash}). The mask follows an object and carries its extent, so the substituted entity inherits the original's scale. The replacement is re-synthesized coherently, posed and lit for the scene, rather than pasted, so no splicing seam exists to be found, and attributes attached to the original entity need not survive. Because masks are derived from real captioned photographs, the manipulated area varies naturally in size and content: it may span an occluding sign and corrupt it conspicuously (Fig.~\ref{fig:additional_farmvan}g---``Proruge'' instead of ``Produce'' in Fig.~\ref{fig:additional_farmvan}a) or cover a small, partly hidden region and leave the result nearly indistinguishable from its base (Fig.~\ref{fig:additional_farmvan}h---the car in the background is different).

\subsubsection{Recursive Generative Inpainting} Panels (h) and (i) 
in all four example figures represent the entirely novel aspect of FakeFlickr: the same entity is masked and repainted in a background that is itself synthetic. No part of the frame is then real, so the cue a detector would normally use is unavailable by design, and detection must rest on the boundary between two generative processes. These panels make visible why current detectors largely fail this test: nothing in their appearance distinguishes the manipulated region from its surroundings.

\FloatBarrier
\bibliography{references}
\end{document}